%% file: main.tex
\documentclass[10pt,twocolumn,letterpaper]{article}

\usepackage{cvpr}
\usepackage{iftex}
\ifXeTeX
  \usepackage{fontspec}
\fi
\input{preamble}
\usepackage{booktabs}
\usepackage{array}
\usepackage{amsmath,amssymb}
\usepackage{graphicx}
\usepackage{tikz}
\usetikzlibrary{positioning,arrows.meta,fit,backgrounds,calc}
\usepackage{xspace}
\usepackage{microtype}
\usepackage{enumitem}
\usepackage{multirow}
\usepackage{colortbl}
\definecolor{cvprblue}{rgb}{0.21,0.49,0.74}
\usepackage[pagebackref,breaklinks,colorlinks,allcolors=cvprblue]{hyperref}

\newcommand{\ours}{SeamPrune\xspace}
\newcommand{\nparam}{22{,}534\xspace}

\makeatletter
\appto\@maketitle{\input{figures/teaser}}
\makeatother

\title{\ours: One Visual-Token Pruner for Any Driving VLA}
\author{Jiayan Deng$^{1}$, Zhengnan Deng$^{1}$, Peng Xu$^{1}$, Pei Long$^{1}$, Shaohua Wan$^{1}$\\
$^{1}$University of Electronic Science and Technology of China, China}

\begin{document}
\maketitle

\input{sec/0_abstract}
\input{sec/1_intro}
\input{sec/2_related}
\input{sec/3_method}
\input{sec/5_experiments}

\input{sec/7_limitations}
\input{sec/8_conclusion}
\input{sec/9_llm_statement}

{
    \small
    \bibliographystyle{ieeenat_fullname}
    \bibliography{main}
}

\end{document}


\maketitle

\section{Experimental protocol details}
\label{sup:protocol}

\paragraph{Fixed evaluation protocol.}
The paired protocol used throughout --- the full 11{,}576-scene navtest
split, a common no-pruning reference, identical diffusion noise, strip
compaction, $k{=}0.5$, three training seeds wherever a baseline comparison is
load-bearing, and 95\% CIs over paired per-scene differences --- is applied
unchanged to every arm of \cref{tab:distill} and \cref{tab:fullall};
absolute PDMS, paired $\Delta$PDMS and intervals are computed by the same
script for all rows. The comparison set spans the unpruned reference,
training-free seam selection, training-label and untrained-head controls, an
alternative teacher depth, and LM-internal efficiency references (FastV,
attention oracle, random selection), so each contrast isolates either the
selector or the training label.

\paragraph{Paired evaluation.}
Every quality comparison in the main paper is paired: the pruned and unpruned
arms receive the same scenario and, on NAVSIM, the diffusion planner is given
the \emph{identical initial noise} per pair, so the paired difference isolates
the effect of pruning rather than sampling variance. We report the paired mean
difference with its standard error and a 95\% confidence interval (normal
approximation); intervals containing zero are reported as statistically
indistinguishable and are never described as improvements. On nuScenes, the
evaluation model is deterministic under greedy decoding, so pairing is exact.

\paragraph{Strip vs.\ pad compaction.}
Pruned sequences must be compacted (\emph{strip}); replacing deleted tokens
with pad embeddings is not neutral. On the 2B backbone the official pad path
introduces a 12--15 point PDMS artifact unrelated to token removal (e.g.\
$-11.9$ points of apparent loss at a 50\% budget that disappears entirely
under strip). All transfer numbers in the main paper use strip.

\paragraph{Seed discipline.}
Random and uniform baselines are run with \textbf{three} independent seeds
wherever a comparison against them is load-bearing; we report the mean and the
seed-level standard deviation, and a significance claim must hold for
\emph{each} seed individually. The protocol is motivated by the measured
seed-to-seed spread of $\pm 0.030$\,m in the nuScenes random baseline
(Suppl.~\ref{sup:failure}) and is applied uniformly to every arm entering a
significance claim.

\paragraph{Efficiency measurement.}
All seven efficiency arms were measured in a single round under one protocol:
one idle H20, one arm per process, serially, 24 scenes $\times$ 3 repetitions
with the first repetition discarded as warm-up ($n{=}48$ per arm),
\texttt{cuda.synchronize} around the planner call, raw per-iteration timings
persisted. Timings from separate measurement rounds are never pooled: the
no-pruning reference itself shifts by more than 2\% between rounds, so a
single-round protocol is required for any latency comparison to be meaningful.

\section{Formalism and ablation algebra}
\label{sup:algebra}

Sec.~3 of the main paper defines the seam composition. Restating it in one
line, with $\mathbf{H}^{(0)}\in\mathbb{R}^{N\times d}$,
$\mathbf{Z}=\phi(\mathbf{H}^{(0)},\mathcal{L})\in\mathbb{R}^{N\times14}$,
one shared $(\mu,\sigma)$ and the scorer $f_\theta$,
\begin{equation}
\mathbf{s}=f_\theta\!\left((\mathbf{Z}-\mu)/\sigma\right),\qquad
\mathcal{I}_k=\mathrm{TopK}(\mathbf{s},\lceil kN\rceil).
\label{eq:composition}
\end{equation}
Three quantities are deliberately decoupled. \textbf{(i)} $\phi$ maps the
$d$-dimensional token to $14$ scalar functionals of
$\hat{\mathbf{h}}_i=\mathbf{h}_i/\|\mathbf{h}_i\|$ and of the layout, so
$\mathbf{Z}$ is $14$-dimensional for every backbone and no weight of
$f_\theta$ carries a $d$-indexed slot; one $(\theta,\mu,\sigma)$ therefore
loads onto any backbone.
\textbf{(ii)} $\mathbf{s}$ contains no $\mathbf{H}^{(\ell\ge1)}$ and no
$A^{(\ell)}$, so the cost of the cut is independent of the decoder depth $L$.
\textbf{(iii)} With $\mathbf{P}=[(t_i,h_i,w_i)]_{i=1}^{N}$ and attention mask
$\mathbf{M}$, the cut is the simultaneous row deletion
$(\mathbf{H}^{(0)},\mathbf{P},\mathbf{M})\mapsto
(\mathbf{H}^{(0)}[\mathcal{I}_k],\mathbf{P}[\mathcal{I}_k],\mathbf{M}[\mathcal{I}_k])$;
surviving token values are never modified, and $\mathbf{P}[\mathcal{I}_k]$
retains the \emph{original} $(t,h,w)$ rather than a contiguous re-index.

\paragraph{Training algebra.}
The teacher is a ranking, not a score field. For the prompt text queries
$\mathcal{Q}_{\mathrm{txt}}$ following the visual block and heads
$\mathcal{H}$,
\begin{equation}
a_i=\frac{1}{|\mathcal{H}|\,|\mathcal{Q}_{\mathrm{txt}}|}
 \sum_{h\in\mathcal{H}}\sum_{q\in\mathcal{Q}_{\mathrm{txt}}}A^{(12,h)}_{q,i},
\quad
y_i=\frac{\log a_i-\overline{\log a}}{\mathrm{sd}(\log a)} .
\end{equation}
With $\tau{=}1$ and $\lambda{=}0.5$, training minimizes
\begin{equation}
\mathcal{L}=-\sum_i \mathrm{softmax}(y/\tau)_i\log\mathrm{softmax}(s)_i
+\lambda\,\mathrm{BCE}\!\left(s-\mathrm{median}(s),\,
\mathbf{1}[i\in\mathrm{top\text{-}half}(y)]\right).
\end{equation}
Only $y$ carries the deep attention ranking; $f_\theta$ sees $\mathbf{Z}$
alone. At deployment $y$, $a_i$ and the twelve decoder layers are all absent.

\paragraph{Paired statistics.}
For arms $A$ and $B$ on the same scenario $i$ with identical diffusion noise,
$\delta_i=\mathrm{PDMS}_A(i)-\mathrm{PDMS}_B(i)$,
$\hat\delta=\bar\delta$,
$\mathrm{se}=\mathrm{sd}(\delta)/\sqrt{n}$ and
$\mathrm{CI}_{95}=\hat\delta\pm1.96\,\mathrm{se}$. An interval containing
zero is reported as \emph{indistinguishable}, never as an improvement. Every
table in this supplementary uses this estimator, including the LOO and label
controls below.

\paragraph{Ablations as controlled perturbations of \cref{eq:composition}.}
\begin{itemize}[leftmargin=1.2em,itemsep=2pt,topsep=3pt]
\item \textbf{Columns of $\phi$ (\cref{sup:ablation}).} Removing any one of
the 14 columns gives a paired interval containing zero, while the greedy
top-5 subset loses $-0.629$ ($[-1.22,-0.04]$). No single $\phi_j$ dominates
$\mathbf{s}$; the ranking is distributed over a 14-d basis that is
low-redundancy but not sparse-compressible. The three PCA coordinates are
exchangeable up to a sign/permutation (\cref{tab:featdef}), which is why
permuting them barely moves the ordering.
\item \textbf{Structure of $f_\theta$ (\cref{tab:capacity}).} A linear
$14{\to}1$ head reaches $\rho{=}0.5894$ and the three-layer MLP
$\rho{=}0.7005$; a 513-parameter MLP already recovers $77\%$ of that gap.
Nonlinearity is necessary, capacity is not the bottleneck --- the learned map
is a shallow function of 14 scalars, not a memorizer of $N$ tokens.
\item \textbf{Label $y$ (\cref{tab:distill}).} Holding $\phi$, $f_\theta$,
the loss, split and seeds fixed and changing \emph{only} $y$ moves held-out
$\rho$ from $0.8419$ to $\approx0$ (permuted, constant, or random init) and
costs $4.54$ / $25.50$ / $2.11$ PDMS points. The signal is in the teacher
labels, not the ListNet objective.
\item \textbf{Layout $\mathcal{L}$ (single-frame degeneracy, Sec.~3 of the
main paper).} When $T{=}1$ and $n_{\mathrm{cam}}{=}1$, $t_{\mathrm{rel}}$,
$\mathrm{cam}$ and $\mathrm{temporal\_cos}$ are constant over $i$, so those
columns of $\mathbf{Z}$ have zero variance and
$\mathrm{rank}(\mathbf{Z}-\mathbf{1}\bar{\mathbf{z}}^{\top})\le11$. Masking
exactly those three is a rank correction, not a retuned heuristic.
\item \textbf{Coordinates $\mathbf{P}$ (\cref{sup:settings}).} Rebuilding
contiguous positions applies a monotone re-index that destroys $(t,h,w)$
separability; with the \emph{same} selector and the same kept tokens it
changes firing by $31.1$ points, and a keep-all control that only rebuilds
positions drops to $52.6\%$. Likewise, pad-substitution on the 2B backbone
introduces a $12$--$15$ point artifact (\cref{sup:protocol}). Both are
integration perturbations of $\mathbf{P}$ and $\mathbf{M}$, not selection
failures.
\item \textbf{Budget head.} The learned per-scene budget collapses to the
majority class and ships inert: \cref{eq:composition} is evaluated at a fixed
$k$, so no extra degree of freedom is added at test time.
\end{itemize}

Together, these six perturbations cover every free quantity in
\cref{eq:composition} --- $\phi$, $f_\theta$, $y$, $\mathcal{L}$,
$\mathbf{P}$ and $k$ --- which is why the same algebra explains both the
positive results and the reported negative ones.

\section{The 14 interface statistics}
\label{sup:features}

For a scene with $N$ tokens laid out as $n_{\mathrm{cam}}$ cameras $\times\,T$
frames $\times\,H \times W$ patches, with $\hat{\mathbf{h}}_i$ the
$\ell_2$-normalized layer-0 embedding of token $i$:

\begin{table}[h]
\centering\small
\setlength{\tabcolsep}{3pt}
\resizebox{\columnwidth}{!}{\begin{tabular}{llp{36mm}}
\toprule
Group & Statistic & Definition \\
\midrule
\multirow{6}{*}{Layout}
 & $\mathrm{grid}_x,\mathrm{grid}_y$ & normalized in-grid column/row \\
 & $t_{\mathrm{rel}}$ & frame index / $(T{-}1)$ \\
 & $\mathrm{cam}$ & camera index / $(n_{\mathrm{cam}}{-}1)$ \\
 & $\mathrm{seq}_{\mathrm{rel}}$ & position / $(N{-}1)$ \\
 & $\mathrm{center}_{\mathrm{dist}}$ & distance to image centre, normalized \\
\midrule
\multirow{3}{*}{Redundancy}
 & $\mathrm{local\_cos}$ & mean cosine to the 4 grid neighbours (same cam, frame) \\
 & $\mathrm{temporal\_cos}$ & cosine to the same cell in other frames \\
 & $\mathrm{knn\_red}$ & mean of top-8 cosines to any token in the scene \\
\midrule
\multirow{5}{*}{Distinctiveness}
 & $\mathrm{norm\_z}$ & token norm, z-scored within its camera \\
 & $\mathrm{typicality}$ & cosine to the camera-mean direction \\
 & $\mathrm{pca}_{1..3}$ & coordinates on the scene's top-3 principal axes (randomized rank-3 PCA, standardized, sign-fixed by positive skew) \\
\bottomrule
\end{tabular}}%
\caption{Complete definitions. Every statistic is a scalar whose definition
does not reference the hidden width $d$; the PCA basis is scene-local and
never persisted, so no component of the scorer is inherited from the training
backbone.}
\label{tab:featdef}
\end{table}

\paragraph{Cost.}
The only super-linear step is the $N \times N$ similarity matrix for
$\mathrm{knn\_red}$; at $N{=}2304$ this is one fused matmul, roughly two
orders of magnitude below a single decoder layer, and it is included in all
measured latencies of the main paper (Table~2).

\section{Full leave-one-out and subset ablations}
\label{sup:ablation}

Removing each of the 14 statistics in turn, and retaining only greedy top-$k$
subsets, tests whether the scorer depends on a small group of its inputs.

\begin{table}[h]
\centering\small
\setlength{\tabcolsep}{3pt}
\resizebox{\columnwidth}{!}{\begin{tabular}{lcc}
\toprule
Feature set & $\Delta$ vs.\ all 14 & 95\% CI \\
\midrule
All 14 (reference) & --- & --- \\
\midrule
drop norm\_z\_cam & $-0.636$ & $[-1.278, +0.006]$ \\
drop center\_dist & $-0.494$ & $[-1.067, +0.079]$ \\
drop seq\_rel & $-0.491$ & $[-0.999, +0.017]$ \\
drop local\_cos & $-0.383$ & $[-0.947, +0.181]$ \\
drop typicality & $-0.334$ & $[-0.955, +0.287]$ \\
drop grid\_y & $-0.326$ & $[-0.823, +0.171]$ \\
drop temporal\_cos & $-0.301$ & $[-0.887, +0.285]$ \\
drop pca3 & $-0.286$ & $[-0.762, +0.190]$ \\
drop knn\_red & $-0.277$ & $[-0.745, +0.191]$ \\
drop pca2 & $-0.259$ & $[-0.788, +0.270]$ \\
drop cam & $-0.179$ & $[-0.689, +0.331]$ \\
drop grid\_x & $-0.084$ & $[-0.620, +0.452]$ \\
drop t\_rel & $+0.004$ & $[-0.433, +0.441]$ \\
drop pca1 & $+0.049$ & $[-0.552, +0.650]$ \\
\midrule
Top-3 subset & $-0.370$ & $[-1.10, +0.36]$ \\
\textbf{Top-5 subset} & $\mathbf{-0.629}$ & $\mathbf{[-1.22, -0.04]}$ \\
Top-7 subset & $-0.336$ & $[-0.97, +0.30]$ \\
Top-9 subset & $-0.396$ & $[-1.08, +0.28]$ \\
\bottomrule
\end{tabular}}%
\caption{All 14 leave-one-out variants (sorted by loss) and greedy top-$k$
subsets, on the 2B zero-transfer arm ($n{=}1000$ paired). Every LOO interval
contains zero --- no single statistic is critical --- but the top-5 subset
loses $0.63$ points with an interval excluding zero: no small subset suffices
either. The information is distributed across the feature groups.}
\label{tab:loo}
\end{table}

\section{Scoring-head capacity ablation}
\label{sup:capacity}

Varying only the capacity of the scoring head, with the split, loss and
training schedule fixed, isolates how much nonlinearity the interface
statistics require.

\begin{table}[h]
\centering\small
\setlength{\tabcolsep}{4pt}
\resizebox{\columnwidth}{!}{\begin{tabular}{lccc}
\toprule
Head & Params & Val $\rho$ & Top-50\% overlap \\
\midrule
Linear $14{\to}1$ & 15 & $0.5894\pm0.0041$ & $0.7149\pm0.0021$ \\
MLP $14{\to}32{\to}1$ & 513 & $0.6747\pm0.0031$ & $0.7571\pm0.0017$ \\
\textbf{MLP $14{\to}128{\to}128{\to}1$} & \textbf{18{,}561} &
  $\mathbf{0.7005\pm0.0032}$ & $\mathbf{0.7698\pm0.0017}$ \\
\bottomrule
\end{tabular}}%
\caption{\textbf{Scoring-head capacity ablation} on the 720-token/3B SFT
cache (8{,}000 scenes; 7{,}200/800 split), \emph{not} the 2{,}304-token/8B
main setting; same split, loss and 20 epochs, best epoch by val $\rho$;
mean $\pm$ seed sd (seeds 0/1/2).}
\label{tab:capacity}
\end{table}

\section{Distillation signal ablation}
\label{sup:distill}

The main paper claims the scorer learns the \emph{teacher's ranking}, not a
generic prior from the loss or the optimiser. To isolate this, we retrain the
identical $14{\to}128{\to}128{\to}1$ head on the same 8B SFT cache
(7{,}238 scenes, 6{,}515/723 split) and the same ListNet-plus-binary loss,
20 epochs, seeds 0/1/2, changing \emph{only the training label}: the fixed
layer-12 attention row; that row permuted independently per scene; a constant
label; and an untrained, randomly initialised head. Held-out Spearman $\rho$
is always measured against the same layer-12 target.

\begin{table}[h]
\centering\small
\setlength{\tabcolsep}{2pt}
\resizebox{\columnwidth}{!}{\begin{tabular}{lccc}
\toprule
Label & Val $\rho$ & $\Delta$PDMS & 95\% CI \\
\midrule
Layer-12 attention & $\mathbf{0.8419\pm0.0003}$ & $\mathbf{-0.03}$ & $[-0.29, +0.24]$ \\
Permuted per scene & $0.0105\pm0.0616$ & $-4.54$ & $[-4.99, -4.08]$ \\
Constant & $-0.0776\pm0.0503$ & $-25.50$ & $[-26.29, -24.72]$ \\
Random init & $0.0333\pm0.0684$ & $-2.11$ & $[-2.50, -1.72]$ \\
\bottomrule
\end{tabular}}%
\caption{\textbf{Distillation signal ablation.} $\rho$: mean $\pm$ seed sd
(seeds 0/1/2) on the 8B cache (7{,}238 scenes, 6{,}515/723 split); this is a
\emph{different} cache from the 3B/720-token capacity study of \cref{tab:capacity},
hence its different absolute $\rho$ scale. $\Delta$PDMS: \emph{paired against the
unpruned agent on all 11{,}576 navtest scenes}, in PDMS points (the same unit as
the paired table of the main paper), with 95\% confidence intervals over paired
per-scene differences; seed-0 checkpoint per arm, $k{=}0.5$, strip compaction,
identical diffusion noise. The layer-12 interval straddles zero, i.e. pruning at
50\% is statistically indistinguishable from not pruning, whereas every control
label degrades significantly.}
\label{tab:distill}
\end{table}

Permuting or flattening the label drives $\rho$ to zero and costs $4.54$ and
$25.50$ PDMS points on the full navtest; the untrained head loses $2.11$ points.
Across three training seeds the paired $\Delta$PDMS is stable and the ordering is
unchanged (layer-12 $-0.04\pm0.04$, permuted $-5.23\pm0.72$, constant
$-24.36\pm1.08$; mean $\pm$ seed sd). The ranking signal therefore comes from
the teacher labels, not from the ListNet objective. The layer-12 row uses the
seed-0 head \emph{retrained for this ablation} on the 8B SFT cache, not the
deployed scorer behind the main paper's paired table; its point estimate
($-0.03$) therefore need not equal the main table's $-0.06$, and both intervals
straddle zero with the same conclusion. All four rows share one evaluation
protocol and are directly comparable to each other.

\section{Full-navtest results for the complete ablation set}
\label{sup:fullall}

All NAVSIM navtest numbers for the distillation and seam-baseline arms below
are measured on the \emph{full} 11{,}576-scene split, paired against the
unpruned agent under identical diffusion noise, strip compaction and
$k{=}0.5$. The distillation-side quantities (val $\rho$, top-50\% overlap)
are computed on the held-out training cache, which is a different object
from the evaluation split. \cref{tab:fullall} consolidates the deployed
result of Table~2, the four label-ablation arms of \cref{tab:distill}, the
layer-6 teacher and the seam-level training-free baseline under that single
full-split protocol.

\paragraph{Comparison set.}
\cref{tab:fullall} covers the arms that act on the seam tokens of a frozen
backbone without any backbone-specific retraining: the deployed scorer, its
label and teacher-depth ablations, and a training-free diversity selector.
Merge-based and LM-internal rules (e.g. Prune2Drive) belong to a different
family, since they adapt or fit the target backbone, and therefore fall
outside the zero-shot transfer setting defined here; they are covered by the
related-work discussion of the main paper. The training-free selector is
deterministic: two independent full-split runs of our Algorithm~1
reproduction yield the same absolute PDMS of $89.03$.

\begin{table*}[t]
\centering\small
\setlength{\tabcolsep}{3pt}
\resizebox{\textwidth}{!}{\begin{tabular}{lccccc}
\toprule
Arm & Teacher & Val $\rho$ (3 seeds) & Top-50\% ovl. & $\Delta$PDMS & 95\% CI \\
\midrule
No pruning & --- & --- & --- & --- & --- \\
\textbf{SeamPrune (Table~2)} & L12 & --- & --- & $\mathbf{-0.06}$ & $[-0.33, +0.21]$ \\
Layer-12 ablation head & L12 & $0.8419\pm0.0003$ & 0.8195 & $-0.03$ & $[-0.29, +0.24]$ \\
Permuted per scene & shuffled L12 & $0.0105\pm0.0616$ & 0.5042 & $-4.54$ & $[-4.99, -4.08]$ \\
Constant & constant & $-0.0776\pm0.0503$ & 0.5348 & $-25.50$ & $[-26.29, -24.72]$ \\
Random init & none & $0.0333\pm0.0684$ & 0.5111 & $-2.11$ & $[-2.50, -1.72]$ \\
Layer-6 teacher$^{\dagger}$ & L6 & $0.9480\pm0.0001$ & 0.9072 & $+0.28$ & $[+0.03, +0.53]$ \\
DivPrune$^{\ddagger}$ & none (training-free) & --- & --- & $-1.46$ & $[-1.81, -1.11]$ \\
VLM-Pruner$^{\star}$ & none (training-free) & --- & --- & $-0.75$ & $[-1.05, -0.44]$ \\
ST-Prune$^{\star}$ & none (training-free) & --- & --- & $-0.47$ & $[-0.77, -0.16]$ \\
\bottomrule
\end{tabular}}%
\caption{\textbf{Complete full-navtest picture.} Paired $\Delta$PDMS and 95\%
CI are computed on the full 11{,}576-scene navtest split with identical
diffusion noise; $\Delta$PDMS is in PDMS points against no pruning. Val $\rho$
and top-50\% overlap are held-out training-cache quantities, independent of the
evaluation-split size. Table~2 reports the deployed scorer, whereas
\cref{tab:distill} reports seed-0 heads retrained for the label ablation, so
their point estimates need not coincide. Absolute full-split PDMS (0--100
scale) is $90.49$ (no pruning), $90.47$ (layer-12 ablation head), $85.95$
(permuted), $64.99$ (constant), $89.03$ (DivPrune), $89.75$ (VLM-Pruner)
and $90.03$ (ST-Prune); the raw evaluation logs store the same values on a
0--1 scale.
$^{\dagger}$The layer-6 teacher is trained on its own 8{,}437-scene cache
(7{,}594/843 split) rather than the 7{,}238-scene L12 cache; the $\rho$ and
overlap columns are computed on the held-out cache of the corresponding
teacher, while $\Delta$PDMS uses the common full-split pairing shared by all
rows.
$^{\ddagger}$DivPrune is reproduced from Algorithm~1 of the CVPR 2025 paper
(Alvar et al.) as a training-free farthest-point greedy selector on the
cosine-distance graph of seam tokens, evaluated under the same full-split
pairing as the learned selectors.
$^{\star}$VLM-Pruner and ST-Prune are \emph{seam-adapted} reproductions: their
published rules act inside the LLM decoder, whereas these rows apply the
corresponding training-free selection criteria to the projected seam tokens
$H^{(0)}$ under the same strip, $k{=}0.5$ and noise pairing, with no decoder
pass and no change to the retained token values.}
\label{tab:fullall}
\end{table*}

\paragraph{DivPrune (seam-level, training-free).}
A learned scorer should be compared with a rule that reads the same seam and
pays no decoder layer. DivPrune (CVPR 2025, Alvar et al.) selects a diverse
subset by farthest-point greedy search on the projected-token cosine-distance
graph; we reproduce its Algorithm~1 and evaluate it under the identical
full-navtest pairing (no training, no attention read, $k{=}0.5$, strip,
identical noise). It loses $1.46$ PDMS points against no pruning
($[-1.81,-1.11]$, interval excluding zero), while the deployed scorer of
Table~2 loses $0.06$ ($[-0.33,+0.21]$, interval containing zero). A
training-free diversity rule at the seam does not reproduce the distilled
ranking. The training-free selector and the training-label controls are
consolidated in \cref{tab:fullall} under one evaluation protocol; the latter
isolate where the learned head's ranking signal comes from.

\paragraph{2026 seam-adapted baselines.}
Two recent training-free selectors enter \cref{tab:fullall} under the same
full-split pairing. VLM-Pruner (arXiv:2512.02700) and ST-Prune
(arXiv:2604.19145) prune inside the LLM decoder using layer-2 keys or
ring-view geometry; at the seam only the projected tokens $H^{(0)}$ are
available, so we port their selection criteria (centrifugal greedy selection
with a spatial-sparsity criterion, and motion-/recency-aware max-min
selection) while keeping strip compaction, $k{=}0.5$, identical noise, no
training and no change to the retained token values. Both rows are
\emph{adapted} reproductions, not the published LM-internal methods, and
lose $0.75$ ($[-1.05,-0.44]$) and $0.47$ ($[-0.77,-0.16]$) PDMS points
against no pruning. A direct arm-to-arm paired difference --- deployed
scorer minus baseline, same scenario and noise, distinct from the
$\Delta$PDMS of \cref{tab:fullall} --- is $+0.69$ ($[+0.38,+0.99]$) and
$+0.41$ ($[+0.10,+0.71]$) points, with both intervals excluding zero. We
claim no ranking beyond these intervals: the deployed scorer's own
interval against no pruning contains zero.

\paragraph{Teacher depth (layer 6).}
Distilling layer-6 text-to-vision attention instead of layer 12 gives a higher
held-out rank correlation ($\rho{=}0.9480\pm0.0001$ vs.\ $0.8419\pm0.0003$)
and a small positive full-navtest $\Delta$PDMS ($+0.28$ points,
$[+0.03,+0.53]$; three-seed mean $+0.26\pm0.02$). The L6 teacher is trained
on its own 8{,}437-scene cache (7{,}594/843 split), while its $\Delta$PDMS
is measured on the same full navtest split and pairing as every other row.
Both teacher depths preserve driving quality at a 50\% budget, and the
difference between them is small relative to the negative-control
degradations. We deploy layer 12, the depth used by the scorer behind
Table~2, so that the reported system uses one teacher depth and one
normalization fit throughout.

\section{Cross-layout boundary by design: full details}
\label{sup:failure}

\paragraph{Setup.}
Scorer trained on ReCogDrive-8B (6 cameras $\times$ 2 frames, hidden 3584),
applied unchanged to a nuScenes planning setup driven by a 3B Qwen2.5-VL model
(single front camera, single frame, hidden 2048), open-loop $L_2$ on 2{,}044
paired samples; three random seeds for the random baseline; identical
per-sample pairing keys across arms.

\paragraph{Three-seed random baseline.}
\begin{table}[h]
\centering\small
\resizebox{\columnwidth}{!}{\begin{tabular}{lccc}
\toprule
 & $\Delta$(rand$-$np) & seam11$-$rand & 95\% CI \\
\midrule
seed 0 & $+0.118$ & $-0.046$ & $[-0.090, -0.002]$ \\
seed 1 & $+0.177$ & $-0.098$ & $[-0.151, -0.044]$ \\
seed 2 & $+0.161$ & $-0.093$ & $[-0.141, -0.046]$ \\
\midrule
mean $\pm$ sd & $+0.152 \pm 0.030$ & & \\
\bottomrule
\end{tabular}}%
\caption{The dimension-aligned probe (seam11) beats random selection under
\emph{each} of three seeds (all intervals exclude zero). The original
14-dimension scorer ($+0.131$) remains inside the random seed spread, so the
single-frame failure is not an artifact of the seed draw; the layout diagnosis
preceded, and was confirmed by, the masked 11-d repair experiment.}
\label{tab:seeds}
\end{table}

\paragraph{Diagnostic quantities.}
Spearman correlation between the scorer output and each input statistic,
measured on the target setting: the original scorer collapses onto
$\mathrm{grid}_y$ ($\rho{=}-0.75$) and selects almost only the upper image
third (retention $0.93/0.56/0.11$ top/middle/bottom; cross-scene selection
overlap $0.75$). Masking the three layout-degenerate statistics during
training restores content-driven behaviour (dominant cues $\mathrm{pca}_1$
$-0.57$, $\mathrm{norm\_z}$ $-0.56$, $\mathrm{typicality}$ $-0.42$; retention
$0.42/0.48/0.58$; overlap $0.67$) at a training-distribution cost of
$\rho\,0.842 \rightarrow 0.830 \pm 0.001$ over three training seeds, with a
label-permutation control at $\rho\,0.366$.

\paragraph{Parser failure rates.}
Pruning induces occasional malformed planner output that the trajectory parser
rejects. These samples are excluded from $L_2$ (identically across arms, so the
paired comparison is unaffected in expectation), but the rate is itself an
outcome: original scorer $8.3\%$, random $8.8\%$, dimension-aligned $4.4\%$,
no-pruning $0\%$.

\section{Efficiency: raw single-round data}
\label{sup:eff}

Raw timings from the single measurement round of \cref{sup:protocol} are
reported per arm in \cref{tab:effraw}, including the right-tail behaviour that
a median-only summary would hide.

\begin{table}[h]
\centering\small
\setlength{\tabcolsep}{3.5pt}
\resizebox{\columnwidth}{!}{\begin{tabular}{lcccc}
\toprule
Configuration & median (ms) & p95 & mean & std \\
\midrule
No pruning            & 597.9 & 630.8 & 598.2 & 23.6 \\
\ours{} @\,50\%       & 469.4 & 483.9 & 475.5 & 25.0 \\
\ours{} @\,70\%       & 411.1 & 439.3 & 417.6 & 16.2 \\
Attn.\ oracle @\,50\% & 473.1 & 483.4 & 476.0 & 11.8 \\
Attn.\ oracle @\,70\% & 440.3 & 458.8 & 443.6 & 8.4 \\
FastV@L2 @\,50\%      & 481.2 & 916.2 & 591.0 & 175.8 \\
FastV@L2 @\,70\%      & 758.2 & 1043.4 & 773.1 & 162.0 \\
\bottomrule
\end{tabular}}%
\caption{All seven arms, one round, one protocol ($n{=}48$/arm; raw
per-iteration timings are persisted). Note the mean$-$median gap for
FastV@L2 ($591.0$ vs.\ $481.2$\,ms at 50\%): the two-stage forward produces
heavy right-tail outliers that a mean-based report would spread over the whole
distribution.}
\label{tab:effraw}
\end{table}

\section{Selection value across settings}
\label{sup:settings}

We additionally measured selection-value on a smaller Qwen2.5-VL backbone
(3B) under two different metrics, before settling on the main benchmark:

\begin{itemize}[leftmargin=1.2em,itemsep=1pt,topsep=2pt]
\item \textbf{Token-mean similarity} (an open-loop proxy): random,
norm-based, and uniform selection were indistinguishable at matched budgets
(max spread $0.007$ across budgets $r \in \{0.25, 0.5, 0.75\}$).
\item \textbf{PDMS} (pseudo-closed-loop): an attention-based selector
(aggregating layer-12 received attention) beat random by $2.58$ points at a
50\% budget, and a perfect per-scene budget oracle reached $+2.7$ points at
$\sim$31\% of the compute.
\end{itemize}

Together with the main-paper result (random costs $5.08$ points on
ReCogDrive-8B), these three settings bracket the question: whether random
pruning suffices depends on the backbone, the metric, and their interaction.
We take this as the reason to distrust any transfer of ``random is enough''
conclusions across settings without a paired, same-budget test.

\paragraph{FPS flattened-position controls (full rows).}
The flattened-position controls of the main fire-rate table, in full:
driving checkpoint $57.0\%$ ($77/135$, $1/170$ false, $832$\,ms p50),
random $43.7\%$ ($59/135$, $0/170$, ---), keep-all $52.6\%$ ($71/135$,
$0/170$, $906$\,ms).

\section{Negative result: learned budget heads}
\label{sup:budget}

Before fixing the budget to the constant 50\% rule, we attempted to learn a
per-scene keep-ratio head: a 4-class predictor ($r \in \{0.25, 0.5, 0.75,
1.0\}$) trained on oracle budget labels derived from exhaustive per-scene
budget sweeps. The predictor collapsed to the majority class ($r{=}0.25$ for
every scene); class-weighted cross-entropy restored the class balance but not
the accuracy, and no variant beat the constant rule. Meanwhile the oracle the
predictor was trained to imitate is worth $+2.7$ points at $\sim$31\% compute
--- the oracle headroom is real, while the learned predictor does not reach
it under this training signal. All paired evaluations therefore use the
constant 50\% budget, held fixed across arms.

\section{Closed-loop evaluation protocol}
\label{sup:b2d}

Closed-loop results use the official Bench2Drive leaderboard evaluator
(CARLA 0.9.15, UE4.26) with an unmodified evaluation protocol; only Python
3.9 compatibility fixes and agent-side interface bugs were patched. Two
randomness sources are pinned for pairing: the traffic-manager seed (shared
across arms) and the diffusion planner's per-frame noise (derived from a
per-arm-constant seed and the frame index, so the same route and frame see
identical noise across arms). Routes: a stratified random subset of 40 of the
220 official routes, sampled with a fixed seed before any evaluation run,
preserving the town distribution. The pruned arm uses the dimension-aligned
11-d single-frame variant of the same recipe (the three layout statistics
that are constant on a single frame are masked; \cref{sup:failure}),
with no retraining or CARLA-specific adaptation.

\section{Qualitative material}
\label{sup:demo}

The accompanying material has three groups: (i) four frozen replays of
\texttt{RouteScenario\_2403} under pinned traffic and per-frame diffusion seeds
--- no pruning, \ours at 50\%, random at 50\%, and FastV@L2 at 50\% --- shown
together with the ego-speed telemetry and the paired 40-route deltas; (ii) a
real-time first-person-game clip illustrating the deployed inference path; and
(iii) representative frames and token-keep maps from the offline firing
benchmark. The four driving arms are frame-by-frame paired, not curated
highlights. All of this material is qualitative and carries no quantitative
claim; the numeric comparisons, their protocols and their confidence intervals
are reported in the main paper.

\section{Qualitative appendix: frames and layouts}
\label{sup:qualitative}

\begin{figure}[h]
\centering
\includegraphics[width=0.48\columnwidth]{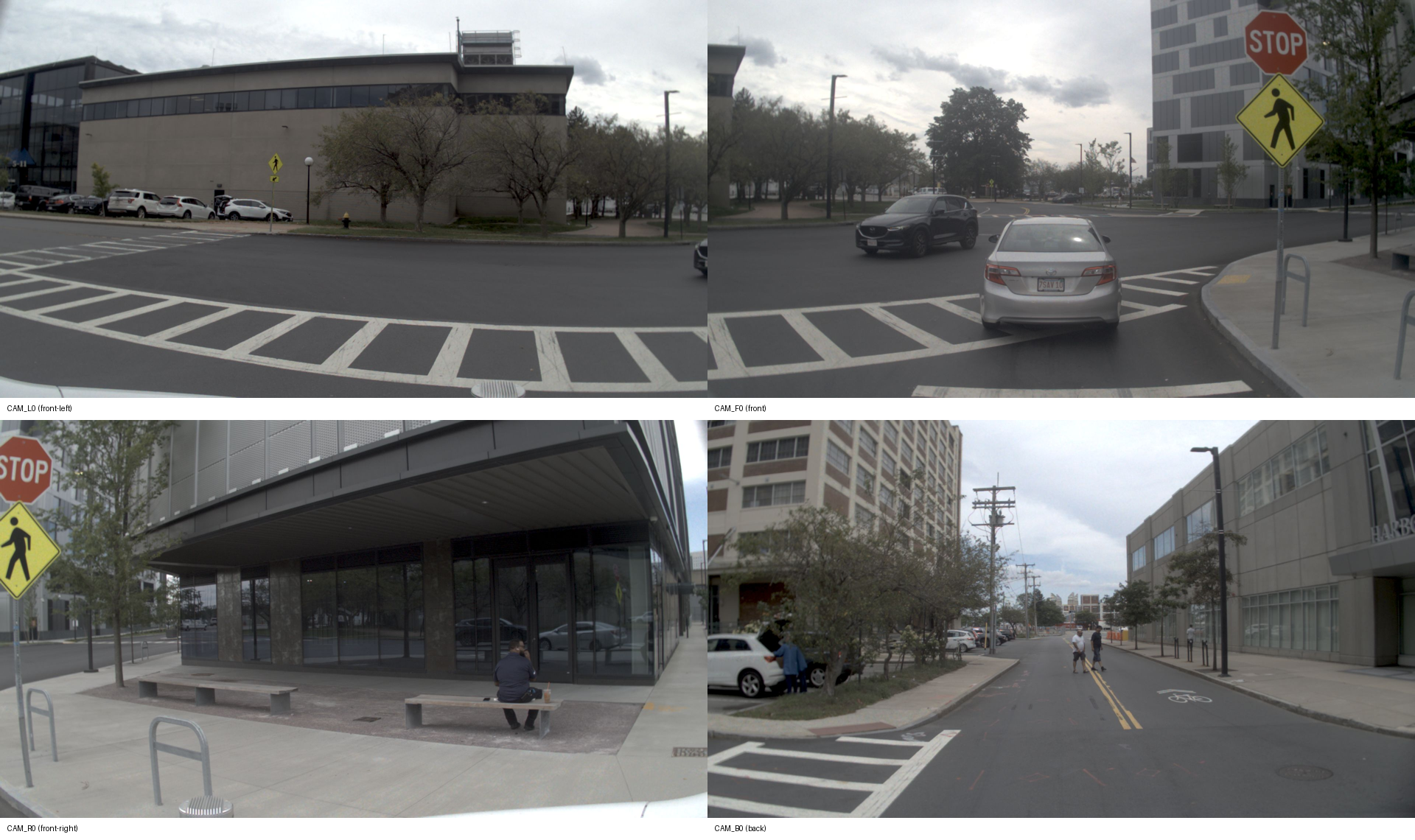}\hfill
\includegraphics[width=0.48\columnwidth]{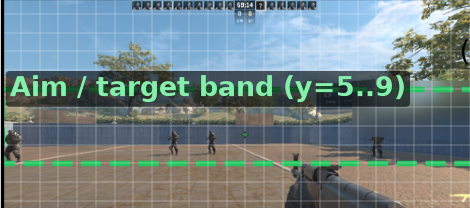}\\[3pt]
\includegraphics[width=0.97\columnwidth]{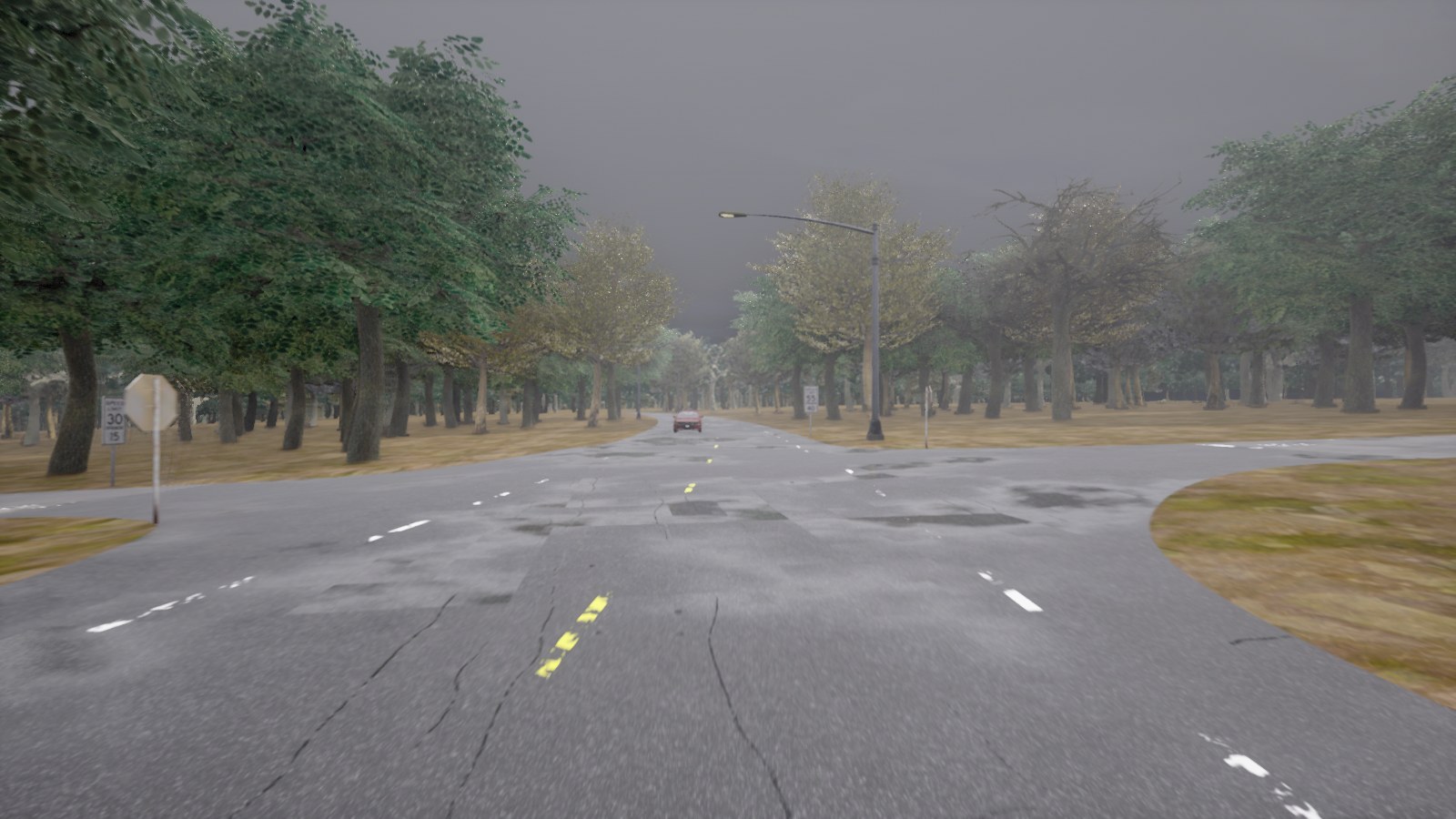}
\caption{\textbf{Representative frames (qualitative only).} Top left: the
four-camera surround layout that supplies the spatial and temporal priors of
the 14 interface statistics. Top right: a firing-benchmark frame with the aim
band. Bottom: a frame from the closed-loop replay. These are illustrative
stills; no score, rate or interval is derived from them.}
\label{fig:qualitative}
\end{figure}

The two settings differ in exactly the layout variables the method is built
on: driving uses multiple cameras and two frames, whereas the first-person
setting uses a single long history stream under 3-D mRoPE. The aim-band and
row-profile analysis of the main paper, and the retention maps in the
accompanying material, are what connect these frames to the selection
behaviour; the stills themselves are not evidence.

%% file: preamble.tex
\usepackage{microtype}



%% file: figures/teaser.tex
\vspace*{4pt}
\begin{minipage}{\textwidth}
\centering
\includegraphics[width=\textwidth]{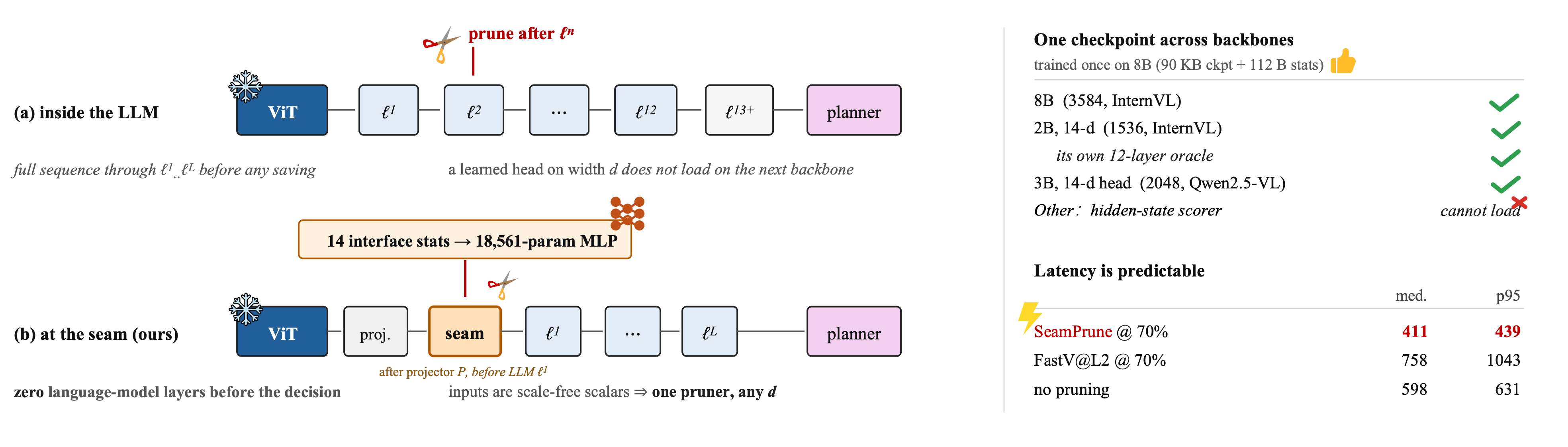}
\captionof{figure}{\textbf{One pruner, trained once, read at the seam.} \emph{Left:} at
the vision--language seam each projected token is described by \textbf{14
width-free statistics} (layout, redundancy, distinctiveness) and scored by an
$18{,}561$-parameter MLP distilled once from layer-12 attention (dashed,
discarded at deployment); the decoder only ever sees kept tokens. \emph{Right:}
the same $90$\,KB checkpoint with zero retraining across scale (8B$\to$2B),
family (Qwen2.5-VL), and task (FPS game; single-frame CARLA takes the masked
11-d variant); scoring before
layer 1 keeps p95 at $439$\,ms where shallow-forward pruning reaches
$1043$\,ms.}
\label{fig:teaser}
\end{minipage}

%% file: sec/0_abstract.tex
\begin{abstract}
Driving vision-language-action models spend their inference on thousands of
visual tokens. Most existing pruning methods read attention to decide which
tokens to drop, which means those language-model layers are already paid;
while a fixed rule at the vision--language interface avoids that cost, it does
not travel as a trained scorer. \ours learns the score at that interface. An
$18{,}561$-parameter MLP reads \textbf{14} width-free statistics ($\mathbf{11}$
on single-frame layouts), trained once by distilling a fixed layer-12
attention row; at test time no language-model layer runs before the cut. On
all 11{,}576 NAVSIM scenarios, keeping half and 30\% of the visual tokens costs
only \textbf{0.06 and 0.05} points of Predictive Driver Model Score (PDMS)
--- both intervals contain zero, statistically
tied with attention-reading SOTA --- while random and uniform pruning at the
same budgets lose \textbf{5.08 and 4.21} points. The method runs at
\textbf{$1.27\times$ and $1.45\times$} end-to-end (\textbf{+27\%/+45\%}
speedup), the lowest latency of any arm. The same 14-d weights
transfer across scale (8B$\to$2B InternVL, 0.09 points) and family
(AutoVLA-3B/Qwen2.5-VL, 0.62 points); on single-frame layouts, where three
statistics degenerate, a dimension-aligned 11-d variant runs closed-loop
CARLA, where route completion rises by \textbf{39 points} with driving score
unchanged. On three
first-person games, with no game data, the same checkpoint posts the highest
firing rate of any arm (\textbf{88.1\%}, against 39.3\% for FastV), and in real-time
play the agent it drives moves more smoothly, responds more promptly, and its
per-round kills essentially always beat the no-pruning baseline.

Project page: \url{https://yanyeoo.github.io/}
\end{abstract}

%% file: sec/1_intro.tex
\section{Introduction}
\label{sec:intro}
Vision-language-action (VLA) models have become a dominant design for
end-to-end driving: surround-view images are encoded into visual tokens,
concatenated with a text prompt, and fed to a language model that emits a
trajectory or an action distribution. The visual side dominates the bill. A
single ReCogDrive-8B~\cite{recogdrive} forward pass on NAVSIM consumes
2{,}304 visual tokens against a few dozen text tokens, so prefill compute and
KV-cache memory are set almost entirely by how many visual tokens survive.
Pruning them is the cheapest available lever.

Almost all existing pruners pull their importance signal from \emph{inside} the
backbone. FastV~\cite{fastv} ranks tokens by attention received in an early
decoder layer; SparseVLM~\cite{sparsevlm} votes with text-to-vision attention;
TransPrune~\cite{transprune} tracks how token representations shift across
middle layers. This is a natural choice, but it carries two structural costs
that are rarely stated together.

\paragraph{Cost 1: pruning cannot start until the language model has run.}
Reading attention at layer $L$ requires pushing the \emph{full} token sequence
through $L$ layers first, and the two-stage forward makes latency bimodal:
FastV@L2, in its official implementation, at a 70\% budget runs \emph{slower
than no pruning at all} (\cref{tab:main}) --- the wrong failure mode for a
driving stack bounded by
tail latency rather than the mean.

\paragraph{Cost 2: a learned scorer is often welded to one backbone.}
A rule that re-reads each backbone's own attention runs on any new model but
pays Cost 1 everywhere. A learned scorer is a different object: if its input
is a hidden state of width $d$, or a reconstruction target tied to one vision
encoder, the checkpoint does not load when $d$ or the encoder changes ---
FastDriveVLA~\cite{fastdrivevla} trains its selector per vision encoder for
this reason, a recurring tax in a field where backbones swap every few
months. The portability we claim is for a \emph{learned} scorer: one set of
weights, read from scalars that do not contain $d$.

We argue that neither cost is necessary, and that the reason is architectural.
Every VLA, regardless of family or scale, contains one place where the
representation is already standardized: the \textbf{seam} between the vision
encoder and the language model, where projected visual tokens are lined up for
the first decoder layer. At that point a token can still be described by
quantities that do not depend on the hidden width at all --- where it sits in
the camera grid, how redundant it is against its spatial and temporal
neighbours, how typical it is of the scene, how it projects onto the scene's
own principal axes. These are \emph{interface statistics}, and they are
available before any language-model layer executes.

\ours makes this concrete. We compute \textbf{14} scale-free statistics per
token in three groups --- layout, redundancy, distinctiveness --- and map them
to an importance score with an $18{,}561$-parameter MLP, trained once on a
single 8B backbone: the teacher is a fixed layer-12 attention row that we
compute once ourselves during training and never read again. At
inference the scorer never touches the language model: scoring costs no
transformer layer, is compatible with FlashAttention (no attention matrix is
ever materialized), and the stored checkpoint, including an unused budget
head, is $90$\,KB.

Our evaluation is deliberately paired and full-set. On all
11{,}576 NAVSIM navtest scenarios, with the diffusion planner's noise held
identical between arms, removing 50\% / 70\% of visual tokens costs
$0.06$ / $0.05$ points of PDMS ---
essentially lossless, and statistically tied
with official FastV@L2 ($+0.07$/$-0.11$) and a 12-layer attention oracle
($+0.21$/$+0.06$), both of which must run the language model first ---
whereas random, uniform, and PruMerge lose $4$--$30$ points and SparseVLM
$2.15$/$4.41$ with a second pass. The budget is not what carries the value;
the selection is.

The portability claim is then tested where it actually bites.\looseness=-1 The \emph{same}
checkpoint, with no retraining, loads onto ReCogDrive-2B across a
$3584{\to}1536$ hidden-width change at $0.09$ points (interval contains zero)
and across LLM families onto AutoVLA-3B (Qwen2.5-VL) at $0.62$ points, with
real-time latency state of the art: scoring before layer 1 gives the lowest
latency of any arm ($1.27\times$/$1.45\times$ end-to-end). Beyond driving, the same checkpoint runs the
offline first-person-shooter (FPS) benchmark spanning three games --- DOOM,
Call of Duty, and Counter-Strike~2 (CS2) --- ($88.1\%$ firing against $39.3\%$ for
FastV) and real-time CS2 play, where the
pruned agent moves more smoothly and lands more kills per round;
single-frame layouts, where three statistics degenerate, take a
dimension-aligned 11-d variant that runs closed-loop CARLA (completion $+39$
points with driving score unchanged).

\paragraph{Contributions.}
\begin{itemize}[leftmargin=1.2em,itemsep=1pt,topsep=2pt]
\item \textbf{Distil attention, then do not read it.} An $18{,}561$-parameter
      MLP is trained once on a fixed layer-12 attention row and, at deployment,
      scores tokens from 14 interface statistics before any decoder layer runs
      (\cref{sec:method}). The stored module (\nparam parameters) is faster
      than every attention-reading pruner (\textbf{+27\%/+45\% end-to-end},
      $1.27\times$/$1.45\times$) and
      essentially lossless on NAVSIM ($-0.06$ points, interval containing
      zero) (\cref{sec:main}).
\item \textbf{Once trained, plug-and-play.} With no retraining, the same
      14-d checkpoint runs open-loop NAVSIM and three first-person games
      ($88.1\%$ firing vs.\ $67.4\%$ random, $39.3\%$ FastV@L2); single-frame layouts,
      where three of the fourteen statistics are constant by construction,
      take a dimension-aligned 11-d variant of the same recipe
      (\cref{sec:singleframe}) --- closed-loop CARLA, completion $+39$ with
      driving score unchanged. Three backbones, three tasks, one recipe,
      two $90$\,KB checkpoints (\cref{sec:closedloop,sec:games}).
\end{itemize}

%% file: sec/2_related.tex
\section{Related Work}
\label{sec:related}

Driving VLAs~\cite{recogdrive,qwen25vl} encode surround views into a long visual-token sequence that dominates prefill cost. Efficient variants mostly target manipulation (phase scheduling~\cite{spvla,adp}, split prefill/action attention~\cite{vlapruner}, closed-loop pruning~\cite{iaprune}); driving evaluations of token pruning remain open-loop, and weight pruning~\cite{porta} or layer-depth analysis~\cite{depthwise} address different questions. We give a driving-trained pruner that then runs closed-loop in CARLA and on a first-person shooter.

Token reduction splits into pruning and merging~\cite{pact}. \emph{Importance pruning} reads a score inside the language model --- FastV~\cite{fastv} (early-layer attention), SparseVLM~\cite{sparsevlm} (text-to-vision votes), TransPrune~\cite{transprune} (representation shift), VisPruner~\cite{vispruner} (visual-cue attention, still read inside the LM's early layers), with TopV~\cite{topv} keeping the family FlashAttention-compatible --- or at the visual interface --- DivPrune~\cite{divprune}, Prune2Drive~\cite{prune2drive}. These are rules that recompute on a new backbone; nothing learned transfers, and an in-backbone attention score is paid for on every backbone. \emph{Similarity merging} (PruMerge~\cite{prumerge}, PACT~\cite{pact}) folds tokens into averages the decoder was not trained on; on driving the centroid rule inverts, preferring road and sky (\cref{tab:main}). \emph{Learned scorers} appear when attention and similarity are weak: FastDriveVLA~\cite{fastdrivevla} ties a reconstruction head to one vision encoder, TokenButler~\cite{tokenbutler} ties a head to one hidden width and layer, DORA~\cite{dora} learns a schedule. A scorer on the raw hidden vector cannot load across widths (\cref{tab:main}); ours reads 14 width-free scalars.

\cref{tab:related} isolates the axes that affect deployment --- where the score is read, whether a test-time attention map is required, how many decoder layers must run before the cut, and whether anything is tied to one backbone. Only \ours combines a learned ranking with zero pre-cut decoder layers and no width-tied fitting; the training-free seam rules recompute a hand-designed criterion on every scene.

\begin{table*}[t]
\centering\small
\setlength{\tabcolsep}{5pt}
\begin{tabular}{llccc}
\toprule
Selector & Score read at & Attention at test time & Decoder layers before cut & Fitting / transfer \\
\midrule
FastV, SparseVLM~\cite{fastv,sparsevlm} & inside decoder & required & 2 / two passes & none; rule per scene \\
DivPrune~\cite{divprune} & seam & none & 0 & none; rule per scene \\
OTPrune$^{\dagger}$ & seam & none & 0 & none; rule per scene \\
VLM-Pruner, ST-Prune$^{\star}$ & seam (adapted) & none & 0 & none; rule per scene \\
Width-tied heads~\cite{fastdrivevla,tokenbutler,dora} & hidden state & varies & $\geq 1$ & tied to one encoder / width / layer \\
\rowcolor{cvprblue!9}
\textbf{\ours} & \textbf{seam} & \textbf{none} & \textbf{0} & \textbf{one 90\,KB scorer, width-free} \\
\bottomrule
\end{tabular}
\caption{\textbf{Deployment-relevant differences only.} Positions and costs
describe the versions evaluated in this paper, not an exhaustive taxonomy.
$^{\star}$VLM-Pruner (arXiv:2512.02700) and ST-Prune (arXiv:2604.19145) are
\emph{seam-adapted} reproductions: the published methods act inside the decoder
and use layer-2 keys, whereas here their selection criteria are applied to the
projected seam tokens with no decoder pass. $^{\dagger}$OTPrune
(arXiv:2602.20205) is likewise evaluated at the seam. The teacher attention
behind \ours is read once during training and never at deployment.}
\label{tab:related}
\end{table*}

%% file: sec/3_method.tex
\section{Pruning at the Seam}
\label{sec:method}

\begin{figure*}[t]
\centering
\includegraphics[width=0.81\textwidth]{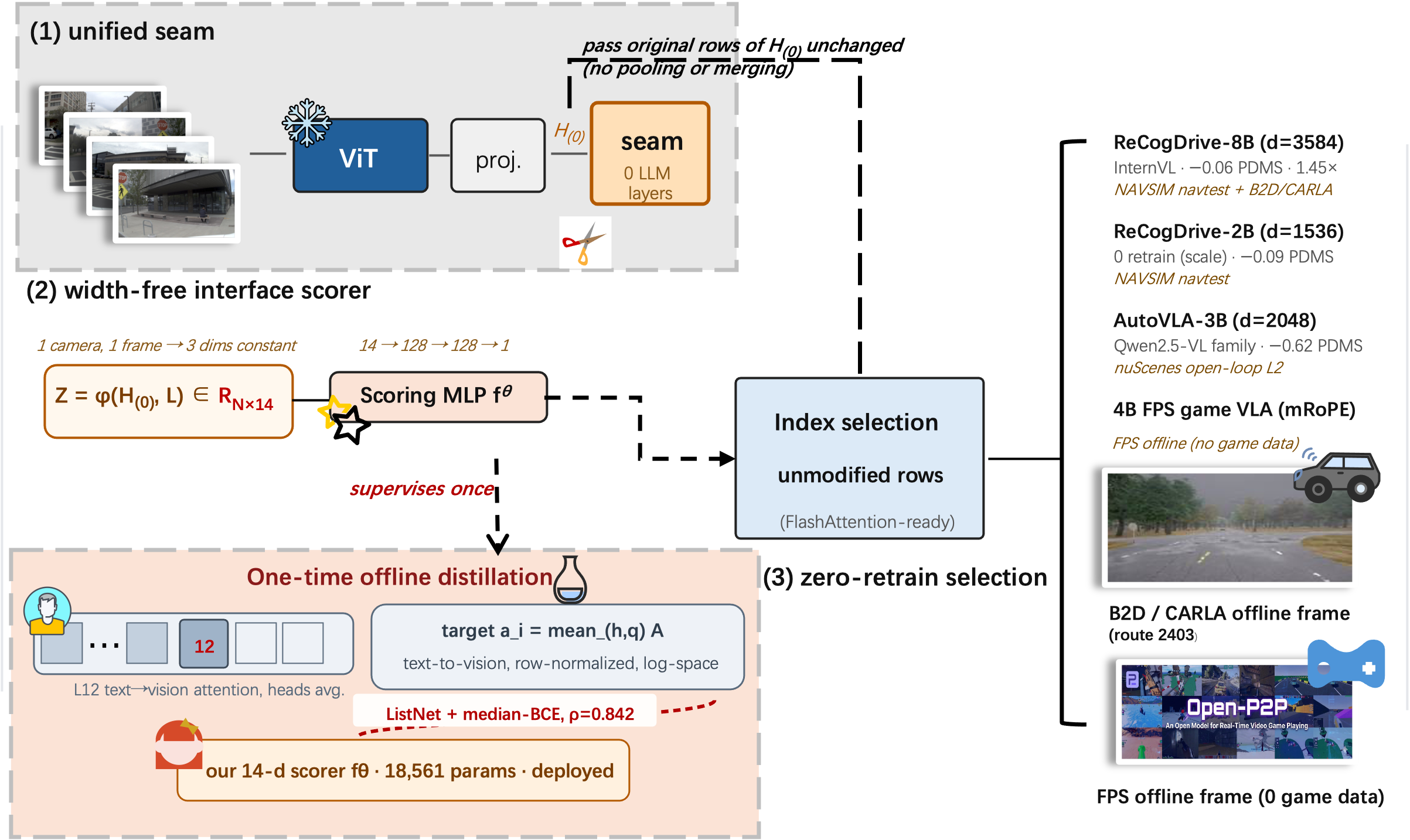}
\caption{\textbf{Overview of \ours.} Every VLA projects visual tokens $\mathbf{H}^{(0)}$ to the \emph{seam} before decoder layer 1; we map each token to 14 width-free statistics $\mathbf{Z}=\phi(\mathbf{H}^{(0)},\mathcal{L})$ (layout, redundancy, distinctiveness) and score them with an $18{,}561$-parameter MLP distilled \emph{once} from layer-12 text-to-vision attention (red, discarded at deployment). TopK then keeps original rows with zero pre-cut decoder layers, transferring with zero retraining across widths ($3584\to 1536$), families (Qwen2.5-VL $2048$), and 3D-mRoPE gameplay.}
\label{fig:method}
\end{figure*}

\subsection{Problem formulation and the seam}
\label{sec:seam}

Write a VLA forward pass (\cref{fig:method}) as
$\mathbf{H}^{(0)} = \mathrm{Proj}\!\left(\mathrm{ViT}(\mathcal{I})\right) \in
\mathbb{R}^{N \times d}$, the projected visual tokens that enter decoder layer
1, followed by $\mathbf{H}^{(\ell)} = \mathrm{Dec}_\ell(\mathbf{H}^{(\ell-1)})$.
We require
the score to depend only on $\mathbf{H}^{(0)}$
and the token layout. The pruning target is an index set: keep
$\lceil kN \rceil$ of the $N$ visual tokens and pass those original rows of
$\mathbf{H}^{(0)}$ to the decoder unchanged. We call this position the
\textbf{seam}. Writing $\phi$ for the interface statistics of
\cref{sec:features}, $\mathcal{L}$ for the token layout, and $f_\theta$ for the
scoring MLP,
\begin{equation}
\begin{aligned}
\mathbf{Z} &= \phi(\mathbf{H}^{(0)}, \mathcal{L}) \in \mathbb{R}^{N \times 14}, \\
\mathbf{s} &= f_\theta\!\left((\mathbf{Z}-\mu)/\sigma\right) \in \mathbb{R}^{N}, \\
\mathcal{I}_k &= \mathrm{TopK}(\mathbf{s}, \lceil kN \rceil), \\
\mathbf{H}^{(0)}_k &= \mathbf{H}^{(0)}[\mathcal{I}_k].
\end{aligned}
\label{eq:seam}
\end{equation}
The last line is an index selection --- no pooling, no merging. A fixed
heuristic on $\mathbf{H}^{(0)}$ lacks the task priority that emerges inside the
language model; a scorer trained directly on $\mathbf{H}^{(0)}$ ties its
weights to the hidden width $d$. We therefore distil a deep token ranking into
$f_\theta$ while restricting its input to the interface statistics
$\phi(\mathbf{H}^{(0)}, \mathcal{L})$, so that the learned scorer transfers
across backbones.

\paragraph{Three invariants behind \cref{eq:seam}.}
The formulation isolates exactly three quantities a deployment could change,
and every supplementary ablation perturbs one of them.
\textbf{(i) Width-free input.} $\phi$ produces scalar functionals of
$\hat{\mathbf{h}}_i$ and $\mathcal{L}$, never a $d$-dimensional projection, so
one $(\theta,\mu,\sigma)$ ranks tokens for any hidden width $d$.
\textbf{(ii) No pre-cut decoder.} $s_i$ depends on $\mathbf{H}^{(0)}$ alone;
no $\mathbf{H}^{(\ell\ge1)}$ or $A^{(\ell)}$ enters, so the $L$-layer forward
is never paid to decide the cut. \textbf{(iii) Position-preserving strip.}
Let $\mathbf{P}=[(t_i,h_i,w_i)]_{i=1}^{N}$ be the original mRoPE coordinates
and $\mathbf{M}$ the attention mask; selection is the simultaneous row deletion
\begin{equation}
(\mathbf{H}^{(0)},\mathbf{P},\mathbf{M})\mapsto
(\mathbf{H}^{(0)}[\mathcal{I}_k],\mathbf{P}[\mathcal{I}_k],\mathbf{M}[\mathcal{I}_k]),
\label{eq:strip}
\end{equation}
not padding and not a re-indexing to contiguous positions. The supplementary
\emph{Formalism and ablation algebra} section writes each ablation as a
controlled perturbation of $\phi$ (leave-one-out / greedy subsets), $f_\theta$
(capacity), the teacher label $y$ (label controls), or $\mathbf{P}$
(strip versus rebuilt coordinates).

Two properties make one score valid across backbones. \textbf{(i) The seam is
architecturally universal}: every VLA materializes projected visual tokens
before decoder layer 1. \textbf{(ii) It admits hidden-width-free descriptions}: although
$\mathbf{H}^{(0)}$ is $d$-dimensional, useful \emph{functionals} of it --- token
cosines, camera-standardized norms, scene principal axes --- are scalars whose
dimension is set by our design, not the backbone.

\subsection{Hidden-width-invariant interface statistics}
\label{sec:features}

For a scene with $N$ tokens laid out as $n_{\mathrm{cam}}$ cameras $\times\,T$
frames $\times\,H \times W$ patches, we compute \textbf{14} statistics per
token. Let $\hat{\mathbf{h}}_i$ be the $\ell_2$-normalized token embedding.
The fourteen numbers fall in three groups; three of them --- $t_{\mathrm{rel}}$,
$\mathrm{cam}$, $\mathrm{temporal\_cos}$ --- carry camera or temporal context
and are constant on a single camera and a single frame. Multi-camera or
multi-frame inputs use the full 14-d scorer; the single-frame layout takes the
masked 11-d variant (\cref{sec:singleframe}).

\paragraph{Layout (6).}
Normalized grid coordinates $\mathrm{grid}_x$, $\mathrm{grid}_y$; relative
frame index $t_{\mathrm{rel}}$; camera index $\mathrm{cam}$; relative sequence
position $\mathrm{seq}_{\mathrm{rel}}$; and distance from the image centre
$\mathrm{center}_{\mathrm{dist}}$. These are free and encode the strong
geometric priors of driving imagery (horizon band, ego-lane region).

\paragraph{Redundancy (3).}
Let $\hat{\mathbf{h}}_i$ be the normalized embedding and $\mathcal{N}_4(i)$ the
existing up, down, left, and right neighbours of $i$ in the same camera and
frame, so a border token has fewer than four. Local redundancy
$r^{\mathrm{local}}_i = |\mathcal{N}_4(i)|^{-1}\sum_{j\in\mathcal{N}_4(i)}
\hat{\mathbf{h}}_i^{\!\top}\hat{\mathbf{h}}_j$ is the mean cosine to those
neighbours. Temporal redundancy $r^{\mathrm{temp}}_i =
\hat{\mathbf{h}}_i^{\!\top}\hat{\mathbf{h}}_{\mathcal{T}_i}$ compares $i$ with
the normalized mean of tokens at the same camera and cell in other frames
($\mathcal{T}_i$), and is zero when there is one frame. Feature-space redundancy
$r^{\mathrm{knn}}_i = \frac{1}{8}\sum_{j\in\mathcal{K}_8(i)}
\hat{\mathbf{h}}_i^{\!\top}\hat{\mathbf{h}}_j$ is the mean cosine to the eight
nearest other tokens (self excluded by setting its similarity to $-1$ before
the top-$k$).

\paragraph{Distinctiveness (5).}
$\mathrm{norm\_z}_i$ standardizes $\|\mathbf{h}_i\|$ within its camera (so
exposure differences across cameras do not leak in);
$\mathrm{typicality}_i = \langle \hat{\mathbf{h}}_i, \overline{\mathbf{h}}
\rangle$ with $\overline{\mathbf{h}}$ the camera-mean direction; and
$\mathrm{pca}_{1..3}$ are coordinates on the scene's own top-3 principal axes
obtained from a rank-3 PCA of the centred token matrix
$\mathbf{X}_c = \mathbf{H}^{(0)} - \mathbf{1}\boldsymbol{\mu}^{\top}$,
$\mathbf{X}_c \approx \mathbf{U}_3\boldsymbol{\Sigma}_3\mathbf{V}_3^{\top}$
with four subspace iterations. Coordinates $\mathbf{X}_c\mathbf{V}_3$ are
divided by their per-axis standard deviation; the sign of axis $m$ is the sign
of its coordinate's third moment (zero left positive). A near-degenerate
singular value can still swap $\mathrm{pca}_1$ and $\mathrm{pca}_2$; this is
immaterial to the deployed score --- permuting the three axes in a frozen
checkpoint changes the ranking by Spearman $0.989$ and the top-half keep set
by $0.958$ (300 scenes), because the three coordinates carry largely
redundant information.

Every one of the \textbf{14} is a scalar whose definition is independent of
$d$. The PCA is recomputed per scene and never stored, so no basis is
inherited from the training backbone. Before the MLP, each coordinate is
standardized by a single $(\mu, \sigma) \in \mathbb{R}^{14 \times 2}$ ---
\textbf{112 bytes} of normalization metadata, not the scorer weights ---
estimated once on the training backbone and reused verbatim everywhere else. The dominant cost is the $N{\times}N$ similarity
matrix needed for $\mathrm{knn\_red}$; at $N{=}2304$ this is a single fused
matmul. In FLOPs the whole scorer (feature extraction, PCA, MLP and the Gram
matrix) is $\approx 3.9\times10^{10}$, about $30\times$ below one decoder
layer's $\approx 1.2\times10^{12}$ --- over one order of magnitude --- and this
cost is paid inside the wall-clock numbers of \cref{sec:setup}.

\subsection{Attention-guided scorer distillation}
\label{sec:scorer}

A 3-layer MLP $14 \to 128 \to 128 \to 1$, with a bias in each layer, has
$18{,}561$ parameters and occupies $74.2$\,KB in fp32. The stored checkpoint
also contains an inert budget head, $56 \to 64 \to 5$, which brings the file
to \nparam parameters and $90$\,KB. Inference does not use that head. The keep
ratio is the evaluation budget, and the head remains clamped to its constant
initialization (\cref{sec:limitations}). We train the scoring MLP by distilling
one attention ranking, recorded before any test-set comparison.

\paragraph{Teacher attention.}
The teacher is the prefill text-to-vision attention at decoder layer 12. The
layer index is fixed in the dump; it is not chosen by comparing depths on
navtest, and the navtest numbers for that ranking are an evaluation
(\cref{tab:main}), not a selection protocol. Let $\mathcal{Q}_{\mathrm{txt}}$
be the prompt text positions strictly following the visual token block,
$\mathcal{H}$ the set of attention heads, and $A^{(12,h)}_{q,i}$ the
post-softmax causal attention weight from text query $q \in \mathcal{Q}_{\mathrm{txt}}$
to visual key $i$ in head $h$. Because every $q \in \mathcal{Q}_{\mathrm{txt}}$
lies after all visual tokens, every pair $(q,i)$ is unmasked under causal
attention. The recorded teacher score averages over heads and text queries:
\begin{equation}
a_i = \frac{1}{|\mathcal{H}|\,|\mathcal{Q}_{\mathrm{txt}}|}
  \sum_{h \in \mathcal{H}} \sum_{q \in \mathcal{Q}_{\mathrm{txt}}} A^{(12,h)}_{q,i}.
\end{equation}
The training target standardizes $a_i$ in log space,
$y_i = (\log a_i - \mathrm{mean}\,\log a)/\mathrm{std}(\log a)$,
with $a_i$ clamped away from zero before the log. On the game model a separate
dump contains a single full-attention map (layer 7, the index nearest 12),
used only to fit an optional game-domain head --- not the driving checkpoint's
teacher, and not the zero-shot transfer of \cref{sec:select}.
The student is $s_i = \mathrm{MLP}((\mathbf{z}_i - \mu)/\sigma)$ with
$\mathbf{z}_i \in \mathbb{R}^{14}$ from \cref{sec:features}. Per scene we
minimize
\begin{equation}
\begin{aligned}
\mathcal{L} = &-\sum_i \mathrm{softmax}(y/\tau)_i \,\log \mathrm{softmax}(s)_i \\
&+ \lambda\, \mathrm{BCE}\!\big(s - \mathrm{median}(s),\;
   \mathbf{1}[i \in \mathrm{top\text{-}half}(y)]\big),
\end{aligned}
\label{eq:distill}
\end{equation}
with $\tau{=}1$ and $\lambda{=}0.5$. The ListNet term matches the teacher's
full order; the binary term matches the set a top-$k$ rule will keep (the
teacher's top half), with the median subtracted so it depends on order, not
scale. Deployed budgets also keep 30\% of the tokens; we have no sweep
separating that term from ListNet at the 70\% deletion rate, so we do not
attribute that operating point to the binary term. On 7{,}238 navtrain scenes the fit takes under 20
minutes on CPU. On held-out driving scenes the student recovers the teacher's
ranking over \emph{all} tokens at Spearman $\rho = 0.842$: deep attention
supplies the ranking signal
once during training, and at deployment the twelve decoder layers are replaced
by $f_\theta$ on the projected interface.

\paragraph{Scorer capacity.}
The head's nonlinearity, not its size, is what carries the signal: a capacity
ablation on the 720-token/3B SFT cache (8{,}000 scenes, seeds 0/1/2; full
table in the supplementary) shows a linear $14{\to}1$ head falls $0.111$
below the $14{\to}128{\to}128{\to}1$ scorer (paired CI $[-0.118,-0.104]$,
far beyond the $0.019$ noise band); a 513-parameter $14{\to}32{\to}1$ MLP
already recovers 77\% of that gain. Nonlinearity is necessary; a large head
is not. (This cache is not the 2{,}304-token/8B main setting.)

\subsection{Zero-retraining token selection and transfer}
\label{sec:select}

Inference keeps the $\lceil kN \rceil$ tokens of largest $s$. Nothing in $s$
refers to a decoder activation, so no attention matrix is formed and the score
is FlashAttention-compatible. The selection is an index set into
$\mathbf{H}^{(0)}$: every surviving token is an unmodified row --- never a
centroid or merge average the decoder was not trained on.

The index set is what transfers, in two modes we do not mix. Zero-shot
transfer loads the same MLP and $(\mu,\sigma)$ with no gradient step and no
attention read on the target backbone (the 2B and 3B rows); domain refinement
refits the same architecture on the target domain's own attention --- the game
distillation of \cref{sec:games} --- and its firing rate is not evidence for
the zero-shot load. Reading attention at layer $L$ cannot move the same way:
the full sequence must pass $L$ decoder layers first, and the quadratic is
paid at hidden width $d$; in \cref{eq:distill}, $y$ is a constant of training,
and the only test-time quadratic is the Gram matrix behind
$\mathrm{knn\_red}$ (\cref{sec:features}). FastV pays the decoder cost on
every scene for a shallow map only, and at a 70\% budget that schedule is
slower than not pruning (\cref{tab:main}).

\subsection{Single-frame layout degeneracy and repair}
\label{sec:singleframe}

The fourteen-dimensional head is the scorer wherever the layout has more than
one camera or more than one frame. On one camera and one frame,
$t_{\mathrm{rel}}$, $\mathrm{cam}$, and $\mathrm{temporal\_cos}$ are constant
--- three dead inputs. nuScenes is that input: there the 14-d head collapsed
to a vertical mask, indistinguishable from random deletion. Retraining on the
same layer-12 labels with those three inputs masked (and no nuScenes image in
the training set) yields the eleven-dimensional mask, used only for this
layout; it restores content-based selection. At inference no attention is
computed and no language-model forward precedes the score.

%% file: sec/5_experiments.tex
\section{Experiments}
\label{sec:experiments}

\input{sec/4_setup}

\subsection{One table: score, scale, and speed}
\label{sec:main}

\begin{table*}[t]
\centering
\renewcommand{\arraystretch}{1.02}
\setlength{\tabcolsep}{4.6pt}
\caption{\textbf{Score, zero-retraining transfer, and H20 latency in one view.}
Paired PDMS $\Delta$ vs.\ each backbone's unpruned baseline over all 11{,}576 NAVSIM scenarios ($3$B: $n{=}11{,}574$), identical diffusion noise. \ours is the only row filling every column without a pre-cut decoder layer: on 8B its CIs straddle zero ($[-0.33,+0.21]$ / $[-0.36,+0.25]$) against $-5.08$ for random, and the same $90$\,KB checkpoint loads onto 2B ($[-0.35,+0.16]$) where a width-tied scorer cannot load at all.
$^{\ddagger}$Crosses LLM family and camera grid ($6{\to}3$), reusing InternVL $(\mu,\sigma)$ unchanged. $^{\S}$2B's own 12-layer oracle, re-computed on 2B (at 70\%, \ours and it lose $0.70$/$0.71$). Latency: \emph{median / p95 (speedup)}, one serial H20 round ($n{=}48$/arm).}
\label{tab:main}
\resizebox{\textwidth}{!}{%
\begin{tabular}{llrrrrrr}
\toprule
 & & \multicolumn{2}{c}{\textbf{NAVSIM-8B ($d{=}3584$)}} & \multicolumn{2}{c}{\textbf{Zero-Retrain (@50\%)}} & \multicolumn{2}{c}{\textbf{8B Latency (ms)}} \\
\cmidrule(lr){3-4}\cmidrule(lr){5-6}\cmidrule(lr){7-8}
LLM fwd & Method & $\Delta$@50\% & $\Delta$@70\% & 2B ($1536$) & 3B$^{\ddagger}$ ($2048$) & @\,50\% drop & @\,70\% drop \\
\midrule
--- & Vanilla (no pruning) & {\color{black!55}(90.5)} & {\color{black!55}(90.5)} & {\color{black!55}(90.9)} & {\color{black!55}(89.1)} & $597.9/630.8$ $(1.00{\times})$ & $597.9/630.8$ $(1.00{\times})$ \\
\midrule
\rowcolor{cvprblue!9}
\textbf{none} & \textbf{\ours (ours, 14-d)} & $\mathbf{-0.06}$ & $\mathbf{-0.05}$ & $\mathbf{-0.09}$ & $\mathbf{-0.62}$ & $\mathbf{469.4}/483.9$ $(\mathbf{1.27}{\times})$ & $\mathbf{411.1}/\mathbf{439.3}$ $(\mathbf{1.45}{\times})$ \\
none & Random & $-5.08$ & $-10.34$ & $-4.49$ & --- & --- & --- \\
\midrule
2 layers & FastV@L2~\cite{fastv} & $+0.07$ & $-0.11$ & --- & --- & $481.2/916.2$ $(1.24{\times})$ & $758.2/1043.4$ $(0.79{\times})$ \\
\midrule
12 layers & Attention oracle & $+0.21$ & $+0.06$ & $-0.29^{\S}$ & --- & $473.1/483.4$ $(1.26{\times})$ & $440.3/458.8$ $(1.36{\times})$ \\
\midrule
width-tied & Hidden-state head ($d{=}3584$) & --- & --- & \multicolumn{1}{c}{\emph{cannot load}} & \multicolumn{1}{c}{\emph{cannot load}} & --- & --- \\
\bottomrule
\end{tabular}%
}
\end{table*}

\begin{figure}[t]
\centering
\includegraphics[width=\columnwidth]{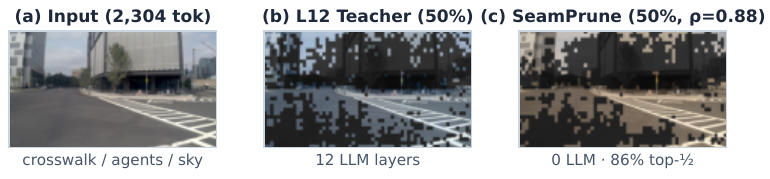}\\[3pt]
\includegraphics[width=0.64\columnwidth]{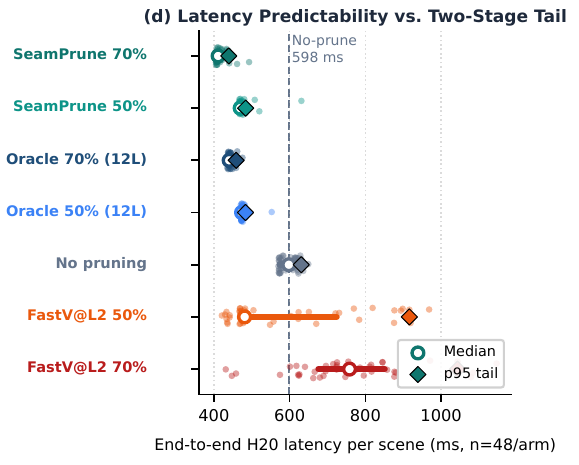}
\caption{\textbf{Foreground retention and latency on NAVSIM.} \textbf{(a--c)} At 50\%, \ours recovers the layer-12 teacher's foreground selection ($\rho{=}0.88$ over foreground tokens, $86\%$ top-half overlap; the all-token $\rho$ is $0.842$) with zero decoder layers. \textbf{(d)} H20 latency ($n{=}48$/arm): \ours stays tightly clustered ($\text{std}=25.0/16.2$\,ms); FastV@L2 spikes (p95 $916/1043$\,ms) and at 70\% is slower than no pruning ($758.2$ vs.\ $597.9$\,ms).}
\label{fig:navsim_eff}
\end{figure}

\cref{tab:main,fig:navsim_eff} put the three claims together: selection matters on a
driving planner, one distilled scorer transfers where hidden-state heads cannot load,
and cutting before layer 1 removes the two-stage latency tail.

\paragraph{Score: selection, not budget, carries the value.}\looseness=-1
Over all 11{,}576 NAVSIM scenarios, \ours at 50\%/70\% costs $0.06$ ($[-0.33,+0.21]$) /
$0.05$ ($[-0.36,+0.25]$) PDMS points, versus random $5.08$/$10.34$ and uniform $4.21$.
Unlike the general-VQA finding of UniPruneBench~\cite{uniprunebench} (random
competitive), driving planning is sensitive to foreground geometry: the
spread here exceeds five points.
PruMerge~\cite{prumerge}'s centroid rule inverts on driving (prefers road and sky,
$-29.80$); SparseVLM~\cite{sparsevlm} loses $2.15$/$4.41$ with a second pass. \ours keeps quality intact and is the fastest
arm. FastV@L2 ($+0.07$/$-0.11$) and the 12-layer teacher ($+0.21$/$+0.06$) sit in the
same near-zero band but run the language model first; \ours matches it with zero
decoder layers and lower latency.

\paragraph{Scale and family: one checkpoint across backbones.}\looseness=-1
The 8B-trained 14-d checkpoint loaded onto ReCogDrive-2B ($d{:}\,3584\rightarrow1536$,
InternVL) with the same $(\mu,\sigma)$, no adapter and zero target forwards costs
$0.09$ points ($[-0.35,+0.16]$), matching that backbone's own 12-layer oracle
($-0.29$) against random $4.49$. At 70\% on 2B, \ours and the oracle lose $0.70$ and
$0.71$ --- oracle parity, not losslessness. Moving across LLM families to
AutoVLA-3B (Qwen2.5-VL, $d{=}2048$) costs $0.62 \pm 0.26$ points ($n{=}11{,}574$,
interval excluding zero). We read this as a combined transfer test --- family,
decoding style, and a 6-to-3 camera grid move at once, without re-estimating
$(\mu,\sigma)$ --- and attribute the $0.62$ points to none of them
individually: the claim is only that the checkpoint still runs and stays
close to its own baseline. The
3-camera grid keeps the full 14-d head. The 11-d mask of \cref{sec:singleframe}
is not a fallback but a prediction: single-view, single-frame layouts void
exactly three of the 14 statistics, and masking precisely those three restores
content-based selection in measurement. A learned scorer on
$\mathbf{H}^{(0)}$ cannot be loaded onto either 2B or 3B at all, whereas
porting \ours copies a $90$\,KB checkpoint and $112$ bytes of normalization
statistics (vs.\ 241K annotated masks per vision encoder in
FastDriveVLA~\cite{fastdrivevla}).

\paragraph{Speed: pruning before layer 1 buys tail predictability.}\looseness=-1
All seven arms come from one serial H20 round ($n{=}48$/arm); bootstrap CIs of
the median are tight for \ours ($[467.8,472.4]$ / $[409.2,416.0]$\,ms) but
wide for FastV@L2 at 50\% ($[473.2,603.4]$\,ms) --- its two-stage forward is
the tail source. \ours matches the oracle's 50\% median ($469.4$ vs.\
$473.1$\,ms, $1.27\times$) and leads by $29.2$\,ms at 70\% ($1.45\times$);
FastV@L2's 50\% median is close, but its p95 reaches $916/1043$\,ms with
$\sim10\times$ our standard deviation, and at 70\% it is \emph{slower than no
pruning}. Prefill FLOPs fall to $0.59\times$/$0.42\times$ and KV cache to
$0.50\times$/$0.30\times$; the scorer's $\approx3.9\times10^{10}$ FLOPs are
about $30\times$ below one decoder layer and are inside every reported
millisecond (\cref{sec:setup}).

\paragraph{Key deltas.}
Three paired gains carry the argument: \textbf{+31.1\,pp} from keeping the
original $(t,h,w)$ coordinates instead of rebuilding contiguous positions
(\cref{sec:games}), \textbf{+39.4} closed-loop completion points
($[+4.3,+74.6]$, 40 paired routes; \cref{tab:closedloop}), and
\textbf{+27\%/+45\%} end-to-end speedup ($1.27\times$/$1.45\times$ at
50\%/30\% keep; \cref{tab:main}). These are not three views of one number:
the first is a position-handling control with the selector held fixed, the
second a driving-quality delta, the third a ratio from one serial latency
round.

\subsection{Closed-loop driving}
\label{sec:closedloop}

\begin{figure}[t]
\centering
\includegraphics[width=0.75\columnwidth]{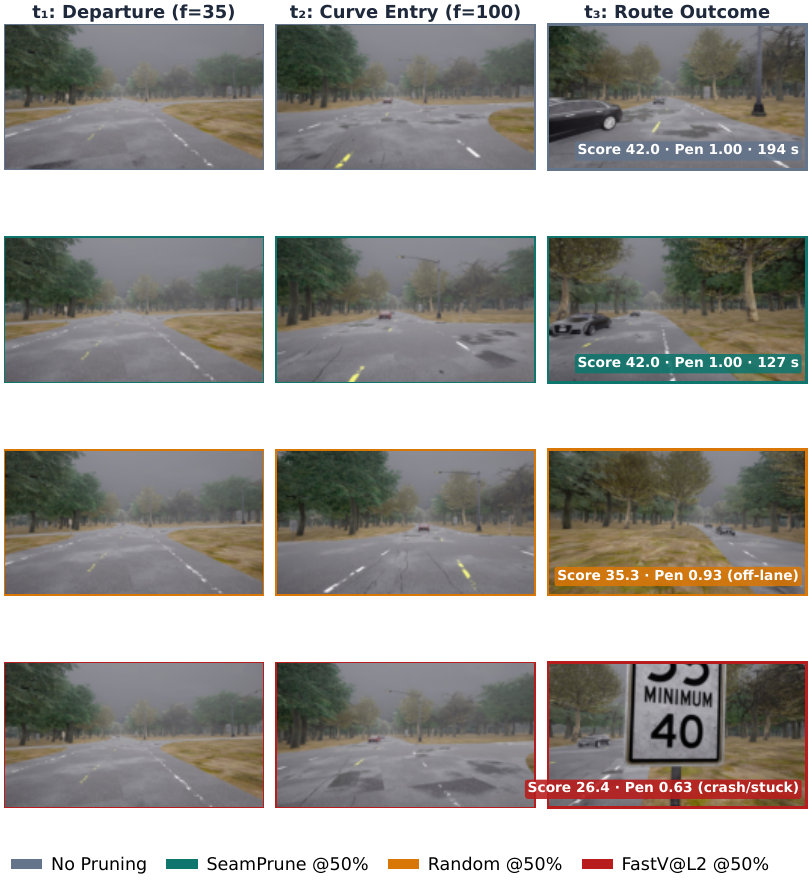}\\[3pt]
\includegraphics[width=0.94\columnwidth]{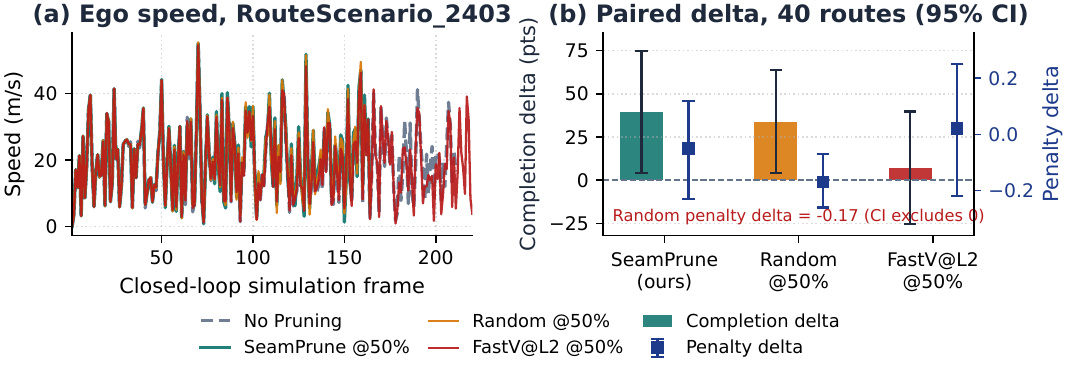}
\caption{\textbf{Closed-loop CARLA: replay and control telemetry.} Top: four arms frame-by-frame on RouteScenario\_2403 under pinned seeds --- \ours at 50\% traces the unpruned trajectory at identical route score ($42.0$ vs.\ $42.0$) in $127$ vs.\ $194$\,s; random drifts off-lane ($35.3$), FastV@L2 collides ($26.4$). \textbf{(a)} Ego speed on the same run. \textbf{(b)} 40-route paired $\Delta$ (\cref{tab:closedloop}): \ours gains $+39.4$ completion ($[+4.3,+74.6]$) with penalty unchanged; random's $+33.9$ costs a significant penalty increase.}
\label{fig:carla}
\end{figure}

\begin{table}[tb]
\centering\scriptsize
\setlength{\tabcolsep}{4.5pt}
\caption{\textbf{Bench2Drive closed-loop} (official evaluator; paired means over 40 pre-registered routes, 95\% CIs under each $\Delta$). The NAVSIM-trained agent runs with no CARLA adaptation (no-prune mean $12.7$) under pinned traffic and diffusion seeds; this experiment loads the single-frame mask of \cref{sec:singleframe}. \ours is the only arm whose completion gain comes without a penalty drop.}
\label{tab:closedloop}
\begin{tabular}{lccc}
\toprule
Arm (keep 50\%) & Driving $\Delta$ & Completion $\Delta$ & Penalty $\Delta$ \\
\midrule
\rowcolor{cvprblue!9}
\textbf{\ours} & $+8.5$ & $\mathbf{+39.4}$ & $-0.05$ \\
\rowcolor{cvprblue!9}
 & {\scriptsize\color{black!60}$[-10.2,+27.1]$} & {\scriptsize\color{black!60}$[+4.3,+74.6]$} & {\scriptsize\color{black!60}$[-0.23,+0.12]$} \\
\addlinespace[2pt]
Random & $+1.0$ & $+33.9$ & $\mathbf{-0.17}$ \\
 & {\scriptsize\color{black!60}$[-7.4,+9.4]$} & {\scriptsize\color{black!60}$[+4.0,+63.8]$} & {\scriptsize\color{black!60}$[-0.26,-0.07]$} \\
\addlinespace[2pt]
FastV@L2 & $+1.2$ & $+7.2$ & $+0.02$ \\
 & {\scriptsize\color{black!60}$[-4.2,+6.6]$} & {\scriptsize\color{black!60}$[-25.2,+39.7]$} & {\scriptsize\color{black!60}$[-0.22,+0.25]$} \\
\bottomrule
\end{tabular}
\end{table}

Everything so far scores trajectories offline or pseudo-closed-loop. We close
the loop with the official Bench2Drive evaluator on CARLA
(\cref{tab:closedloop,fig:carla}). The agent is the same NAVSIM-trained ReCogDrive-8B
with no CARLA-specific adaptation, run through the unmodified leaderboard
protocol; no-prune itself fails (deviates from the route) on several probe
routes, which is expected for a zero-transfer agent and is precisely why every
number is a paired difference under identical traffic and per-frame diffusion
seeds.

The reading is clean. Pruning half the visual tokens leaves the paired driving
score and infraction penalty statistically unchanged while \emph{route
completion rises by 39.4 points} (CI $[+4.3, +74.6]$): the pruned agent simply
gets further along the same routes. Random selection also raises completion,
but buys it with a significantly heavier infraction penalty ($-0.17$,
$[-0.26, -0.07]$); FastV@L2 is neutral on every metric. \cref{fig:carla} shows
all four arms frame-by-frame on \texttt{RouteScenario\_2403}.

\subsection{Beyond driving: zero-retraining transfer to an FPS game}
\label{sec:games}

\begin{figure}[tb]
\centering
\includegraphics[width=0.78\columnwidth]{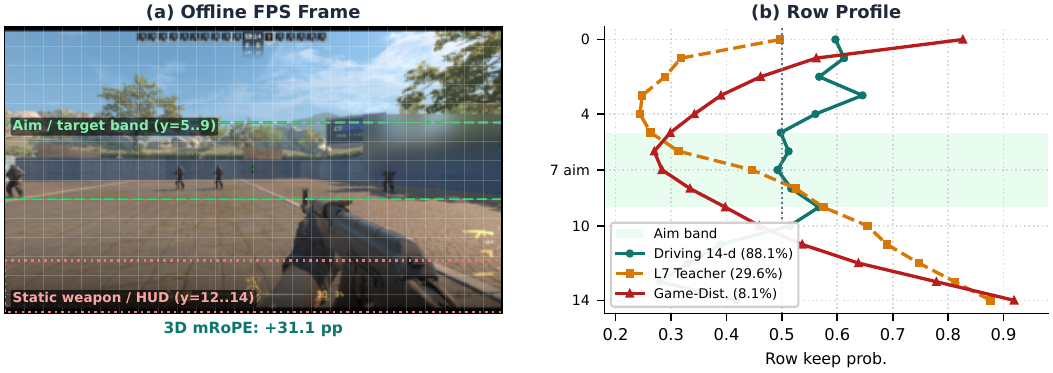}\\[3pt]
\includegraphics[width=0.78\columnwidth]{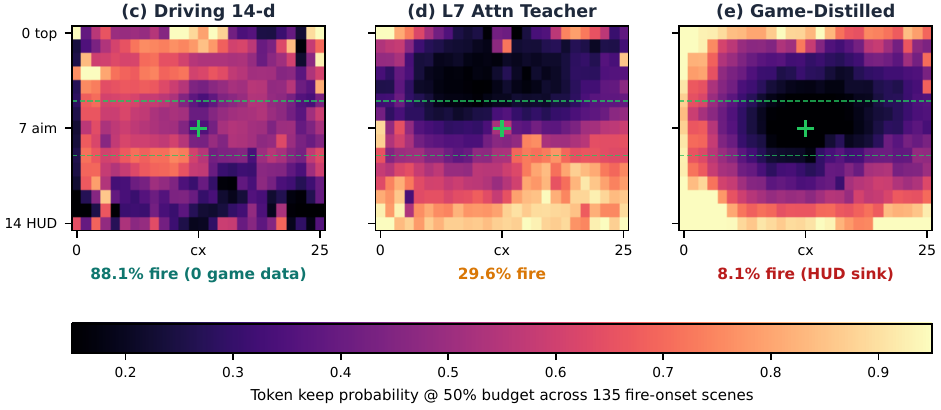}
\caption{\textbf{Firing benchmark (three games): frame, retention maps, and row profiles.} \textbf{(a)} A representative frame ($7{,}800$ tokens) with the aim band ($y{=}5..9$) vs.\ static weapon/HUD rows ($y{=}12..14$); keeping 3D mRoPE $(t,h,w)$ coordinates upon deletion recovers $+31.1$\,pp. \textbf{(b)} Row profiles of the three selectors. \textbf{(c--e)} Token-keep maps at 50\% budget over 135 should-fire onsets: the driving 14-d head retains the aim band ($50\text{--}57\%$, firing $88.1\%$), while the game's own L7 attention ($29.6\%$) and the game-distilled student ($8.1\%$, $\rho{=}0.53$) sink tokens into border/HUD rows and carve a $27\%$ hole over the crosshair.}
\label{fig:game}
\end{figure}

\begin{table}[t]
\centering\scriptsize
\setlength{\tabcolsep}{3.8pt}
\caption{\textbf{Firing benchmark across three first-person games} (DOOM, Call of Duty, CS2; keep 50\%; 135 should-fire onsets, 170 quiet conditions). Driving rows load the NAVSIM checkpoint with zero game data; game-distilled rows fit the game model's layer-7 attention ($29.6\%$ used directly). Latency is single-GPU p50, warm-up excluded.}
\label{tab:games}
\begin{tabular}{lccc}
\toprule
Arm (keep 50\%) & Fire rate (95\% CI) & False & GPU p50 \\
\midrule
No pruning & $83.0\%$ {\scriptsize$[75.7,88.4]$} & $0/170$ & $965$\,ms \\
\rowcolor{cvprblue!9}
\textbf{Driving, 14-d (ours)} & $\mathbf{88.1\%}$ {\scriptsize$[81.6,92.6]$} & $1/170$ & --- \\
Driving, 11-d & $88.1\%$ {\scriptsize$[81.6,92.6]$} & $0/170$ & $831$\,ms \\
Random (coord.\ kept) & $67.4\%$ {\scriptsize$[59.1,74.7]$} & $0/170$ & $824$\,ms \\
FastV@L2 (coord.\ kept) & $39.3\%$ {\scriptsize$[31.4,47.7]$} & $0/170$ & $1710$\,ms \\
\midrule
Game L7 attn.\ teacher & $29.6\%$ {\scriptsize$(40/135)$} & $0/170$ & $812$\,ms \\
Distilled on game, 14-d & $8.1\%$ {\scriptsize$(11/135)$} & $0/170$ & $789$\,ms \\
Distilled on game, 11-d & $9.6\%$ {\scriptsize$(13/135)$} & $0/170$ & --- \\
\bottomrule
\end{tabular}
\end{table}

The seam claims backbone-agnosticism, not domain-agnosticism --- how far does
the one trained checkpoint travel? We take a 4B game-playing VLA (Qwen3-VL
fine-tuned on P2P first-person data~\cite{openp2p}, mRoPE positions) and run a
firing benchmark spanning three first-person games --- DOOM, Call of Duty, and CS2 ---
(135 should-fire moments where an enemy enters
the crosshair, 170 hold-fire); both driving checkpoints are loaded unchanged,
with no game data (\cref{tab:games}).

\paragraph{Position handling dominates.} On the game backbone's 3-D mRoPE,
rebuilding contiguous positions after deletion drops the driving head to
$57.0\%$, and a \emph{keep-all} control that only rebuilds positions drops to
$52.6\%$ ($p{=}8.2\times10^{-10}$): the loss is an integration artifact, not
selection. Keeping each token's original $(t,h,w)$ --- computing positions on
the full sequence and dropping pruned tokens from embeddings, position ids and
attention mask together --- recovers $31.1$ points, an unreported requirement
presumably because most VLM pruning targets 1-D-RoPE LLaVA models.

\paragraph{With positions kept, selection transfers.} At 50\% the 14-d driving
head fires on $88.1\%$ of onsets ($119/135$) with one false fire in 170; the
11-d head fires on the same $119/135$ with none. No pruning is $83.0\%$
(intervals overlap --- we claim no \emph{degradation}, not superiority).
Random ($67.4\%$) and FastV@L2 ($39.3\%$) are separated at 95\%; FastV also
loses on latency ($1710$\,ms). The kept-coordinate integration runs at $831$
vs.\ $965$\,ms (encoding vision twice, so $14\%$ is a lower bound); at 70\%
the driving head holds $85.9\%$ vs.\ random $77.0\%$.

\paragraph{Per-domain distillation fails; the teacher is why.} A game-domain
head distilled from the game model's own attention fires on $11/135$ onsets
($8.1\%$, 14-d) and $13/135$ ($9.6\%$, 11-d); held-out
$\rho{=}0.530\pm0.012$ (14-d), $0.509$ masked. The control locates the cause:
keeping the top half \emph{by the recorded layer-7 attention itself} fires on
only $29.6\%$ --- $37.8$ points below random --- and the student's top-50
overlaps the teacher's by only $0.68$. In this domain the backbone's attention
ranking is not an importance signal for the action path, while the statistics
distilled from it on driving transfer zero-shot (\cref{tab:games,fig:game}).

\paragraph{Real-time play.} Against the no-pruning agent, five 5-minute
real-time Counter-Strike~2 workshop-range rounds average $23$ vs.\ $18$ kills
per round, with smoother movement and turning (videos in the supplementary).

%% file: sec/4_setup.tex
\subsection{Setup}
\label{sec:setup}

\paragraph{Backbones and baselines.}
Three driving VLAs spanning two LLM families and a $2.3\times$ range of hidden
widths: \textbf{ReCogDrive-8B} (InternVL encoder + diffusion planner, hidden
3584) as the single training backbone; \textbf{ReCogDrive-2B} (1536); and
\textbf{AutoVLA-3B} (Qwen2.5-VL, 2048). A fourth backbone, a 4B game-playing
VLA (Qwen3-VL, mRoPE) fine-tuned on open Pixel2Play first-person
data~\cite{openp2p}, appears only in \cref{sec:games}; none of its data or
weights touches the pruner's training.

\paragraph{Benchmarks and metrics.}
Primary benchmark: NAVSIM~\cite{navsim} navtest, PDMS, all 11{,}576 scenarios.
Baselines are grouped by \emph{how much language model they must run}, the
axis our method changes: \emph{zero forward} --- random, uniform
(checkerboard), PruMerge~\cite{prumerge}, and ours; \emph{shallow} ---
FastV@L2~\cite{fastv} (official implementation, two full-sequence layers);
\emph{deep} --- a 12-layer attention oracle (the signal we distil) and
SparseVLM~\cite{sparsevlm} (two passes).
Every comparison is \emph{paired} --- same scenario, identical diffusion noise
--- so differences isolate pruning; a 95\% CI containing zero is reported as
statistically indistinguishable, never as an improvement (paired protocol,
seed discipline, and latency measurement details are in the supplementary).
All pruned sequences are compacted (\emph{strip}): the official pad path
costs 12--15 points on 2B, large enough to invert conclusions.
Beyond NAVSIM, the same checkpoint family runs with no retraining on a
firing benchmark spanning three first-person games (DOOM, Call of Duty, CS2) with no
game data (\cref{sec:games}, 14-d
head) and on open-loop nuScenes planning (\cref{sec:singleframe}, 11-d
variant); closed-loop CARLA (\cref{sec:closedloop}) uses the 11-d
single-frame mask, as the Bench2Drive agent consumes a single frame.

%% file: sec/7_limitations.tex
\section{Limitations}
\label{sec:limitations}

\paragraph{Quality.}
On the training backbone \ours loses $0.06$ PDMS points with an interval containing zero (\cref{tab:main}), while competing pruners lose $2$--$30$. At 70\% on 2B both we and the backbone's own oracle lose about $0.70$ points --- oracle parity, not losslessness.

\paragraph{What ``any VLA'' means, and the layout boundary.}
The title's \emph{any driving VLA} is a structural claim: every VLA has the seam, and the 14 statistics never reference hidden width, so one checkpoint loads onto any backbone at a \emph{fixed} token layout. We verify this across two LLM families and widths $1536$--$3584$; we do not claim any token layout. The boundary was found from the inside: a single-view single-frame layout voids exactly three of the 14 statistics, and masking precisely those three restores content-based selection (\cref{sec:singleframe}). Long history was tested only on the twenty-frame game (a firing task); several statistics encode surround-view priors that may not carry to manipulation or navigation VLAs.

\paragraph{Fixed budgets.}
The pruning ratio is a fixed hyperparameter ($k{=}0.5$ throughout). The budget head ships inert (clamped to 50\%) because a learned per-scene ratio predictor collapsed to the majority class, though a perfect-budget upper bound reaches $+2.7$ points at $\sim$31\% compute; on the game, the scorer runs once over the stacked history with a single global top-$k$. The seam supplies per-token scores essentially for free, and a more dynamic and adaptive budget controller on top of them --- per scene, per frame, per budget --- is a natural next step that we hope future work will make flexible and elegant.

\paragraph{Closed-loop scope.}
\cref{sec:closedloop} reports paired averages over 40 pre-registered routes under pinned seeds; absolute scores are low for every arm because the NAVSIM agent is not simulator-adapted, and the driving-score interval contains zero. Simulator-adapted agents and real deployment remain open.

%% file: sec/8_conclusion.tex
\section{Conclusion}
\label{sec:conclusion}

Visual-token pruning for driving VLAs has been framed as finding a better
importance signal inside the language model; we argue the consequential
choice is \emph{where} it is read. At the vision--language seam, 14
hidden-width-free statistics and an $18{,}561$-parameter MLP, distilled once
from layer-12 attention, are essentially lossless on NAVSIM ($0.06$ PDMS
points, interval containing zero, versus $2$--$30$ for competing pruners),
run at the lowest latency in the table (p95 cut by up to $604$\,ms), and
--- because the description carries no hidden width --- one $90$\,KB
checkpoint moves from 8B to 2B with no retraining or adapter, where
hidden-state scorers cannot be instantiated. The same checkpoint runs, with
no game data, on three first-person games (DOOM, Call of Duty, CS2), and its
dimension-aligned 11-d variant runs closed-loop in CARLA (completion $+39$,
penalty unchanged). The one boundary is design, not failure: statistics
tied to the token layout are \emph{meant} not to transfer, and the derived
11-d mask is the correct head for single-view layouts. To fit a pruning
head to your own backbone, record a teacher forward once and fit on CPUs
alone.

%% file: sec/9_llm_statement.tex
\section*{LLM Usage Statement}
\label{sec:llm}

Large language models were used in the preparation of this submission in the
following ways. (i) \emph{Writing assistance}: chat assistants (GLM~3.5,
Kimi~K3, and Gemini~4) were used to copy-edit prose, tighten phrasing, and
check LaTeX formatting; all technical claims, numbers, and their
interpretation were written and verified by the authors against the logged
experimental records. (ii) \emph{Engineering assistance}: agentic coding
tools (Claude Code, running Claude Opus~5.5) were used to help write and
debug evaluation, aggregation, and plotting scripts, and to help diagnose
infrastructure failures (GPU scheduling, checkpoint loading, measurement
protocol bugs). (iii) \emph{Figure preparation}: all figures were produced
by deterministic Python scripts (matplotlib) that read directly from the
logged experimental records; LLM assistants (GLM~3.5, Hunyuan~4, Kimi~K3,
Gemini~4, and Claude Opus~5.5) were used only as auxiliary aids in this
process---drafting and iterating on plotting code, suggesting figure
layouts, color schemes, and axis annotations, and translating hand-drawn
sketches into plotting commands. No figure content (data points, curves,
error bars, or axis values) was authored, generated, or interpolated by an
LLM; every plotted quantity is read verbatim from the logs by the released
scripts, and the authors visually checked each final figure against the
source logs before inclusion. (iv) \emph{Literature search}: an LLM-assisted
search tool was used to locate related work; all cited papers were read by
the authors in their original form, and no citation was included on the
basis of an LLM summary alone.

LLMs were not used to generate experimental results, to fabricate or impute
any data point, or to make research decisions. The authors take full
responsibility for the content of this paper, including any error introduced
during LLM-assisted editing. We additionally note that the method itself
contains no LLM-generated component: the pruning scorer is a conventional
MLP trained on logged attention targets.

%% file: main.bib
@inproceedings{recogdrive,
  title={{ReCogDrive}: A Reinforced Cognitive Framework for End-to-End Autonomous Driving},
  author={Li, Yongkang and Jia, Kaixin and Qin, Hao and Wang, Dongxu and Gao, Hao and Li, Zhaoxiang},
  booktitle={Proc. IEEE/CVF Conf. Comput. Vis. Pattern Recognit. (CVPR)},
  year={2026}
}

@inproceedings{navsim,
  title={{NAVSIM}: Data-Driven Non-Reactive Autonomous Vehicle Simulation and Benchmarking},
  author={Dauner, Daniel and Hallgarten, Marcel and Li, Tianyu and Weng, Xinshuo and Huang, Zhiyu and Yang, Zetong and Li, Hongyang and Gilitschenski, Igor and Ivanovic, Boris and Pavone, Marco and Geiger, Andreas and Chitta, Kashyap},
  booktitle={Adv. Neural Inf. Process. Syst. (NeurIPS)},
  year={2024}
}

@inproceedings{fastv,
  title={An Image is Worth 1/2 Tokens After Layer 2: Plug-and-Play Inference Acceleration for Large Vision-Language Models},
  author={Chen, Liang and Zhao, Haozhe and Liu, Tianyu and Bai, Shuai and Lin, Junyang and Zhou, Chang and Chang, Baobao},
  booktitle={Proc. Eur. Conf. Comput. Vis. (ECCV)},
  year={2024}
}

@inproceedings{sparsevlm,
  title={{SparseVLM}: Visual Token Sparsification for Efficient Vision-Language Model Inference},
  author={Zhang, Yuan and Fan, Chun-Kai and Ma, Junpeng and Zheng, Wenzhao and Huang, Tao and Cheng, Kuan and Gudovskiy, Denis and Okuno, Tomoyuki and Nakata, Yohei and Keutzer, Kurt and Zhang, Shanghang},
  booktitle={Proc. Int. Conf. Mach. Learn. (ICML)},
  year={2025}
}

@inproceedings{transprune,
  title={{TransPrune}: Token Transition Pruning for Efficient Large Vision-Language Model},
  author={Li, Ao and Duan, Yuxiang and Liu, Jinghui and Lu, Huchuan and Wang, Lihe},
  booktitle={Proc. IEEE/CVF Conf. Comput. Vis. Pattern Recognit. (CVPR)},
  year={2026}
}

@inproceedings{pact,
  title={{PACT}: Pruning and Clustering-Based Token Reduction for Faster Visual Language Models},
  author={Dhouib, Mohamed and Buscaldi, Davide and Vanier, Sonia and Shabou, Aymen},
  booktitle={Proc. IEEE/CVF Conf. Comput. Vis. Pattern Recognit. (CVPR)},
  year={2025}
}

@inproceedings{topv,
  title={{TopV}: Compatible Token Pruning with Inference Time Optimization for Fast and Low-Memory Multimodal Vision Language Model},
  author={Yang, Cheng and Zhang, Yang and Xu, Zhuo and Chen, Kai and Lin, Dahua},
  booktitle={Proc. IEEE/CVF Conf. Comput. Vis. Pattern Recognit. (CVPR)},
  year={2025}
}

@inproceedings{divprune,
  title={{DivPrune}: Diversity-Based Visual Token Pruning for Large Multimodal Models},
  author={Alvar, Saeed Ranjbar and Singh, Gursimran and Akbari, Mohammad and Zhang, Yong},
  booktitle={Proc. IEEE/CVF Conf. Comput. Vis. Pattern Recognit. (CVPR)},
  year={2025}
}

@inproceedings{prumerge,
  title={{LLaVA-PruMerge}: Adaptive Token Reduction for Efficient Large Multimodal Models},
  author={Shang, Yuzhang and Cai, Mu and Xu, Bingxin and Lee, Yong Jae and Yan, Yan},
  booktitle={Proc. IEEE/CVF Int. Conf. Comput. Vis. (ICCV)},
  year={2025}
}

@inproceedings{vispruner,
  title={Beyond Text-Visual Attention: Exploiting Visual Cues for Effective Token Pruning in VLMs},
  author={Zhang, Qizhe and Cheng, Aosong and Lu, Ming and Zhang, Renrui and Zhuo, Zhiyong and Cao, Jiajun and Guo, Shaobo and She, Qi and Zhang, Shanghang},
  booktitle={Proc. IEEE/CVF Int. Conf. Comput. Vis. (ICCV)},
  year={2025}
}

@inproceedings{prune2drive,
  title={{Prune2Drive}: A Plug-and-Play Framework for Accelerating Vision-Language Models in Autonomous Driving},
  author={Zhang, Minhao and Wang, Zheng and Li, Yifan and Zhang, Linfeng},
  booktitle={Proc. IEEE/CVF Conf. Comput. Vis. Pattern Recognit. (CVPR)},
  year={2026}
}

@article{uniprunebench,
  title={Can Visual Input Be Compressed? A Visual Token Compression Benchmark for Large Multimodal Models},
  author={Tian, Tianfan and Zhao, Hanrui and Wang, Yifan and Liu, Qi and Zhang, Kai},
  journal={arXiv preprint arXiv:2511.02650},
  year={2026}
}

@inproceedings{fastdrivevla,
  title={{FastDriveVLA}: Efficient End-to-End Driving via Plug-and-Play Reconstruction-Based Token Pruning},
  author={Cao, Jiajun and Zhang, Qizhe and Jia, Peidong and Zhao, Xuhui and Lan, Bo and Zhang, Xiaoan and Li, Zhuo and Wei, Xiaobao and Chen, Sixiang and Li, Liyun and Liu, Xianming and Lu, Ming and Wang, Yang and Zhang, Shanghang},
  booktitle={Proc. AAAI Conf. Artif. Intell. (AAAI)},
  year={2026}
}

@inproceedings{spvla,
  title={{SP-VLA}: A Joint Model Scheduling and Token Pruning Approach for Vision-Language-Action Model Acceleration},
  author={Li, Ye and Wang, Yuan and Chen, Zhipeng and Shen, Li and Tao, Dacheng},
  booktitle={Proc. Int. Conf. Learn. Represent. (ICLR)},
  year={2026}
}

@inproceedings{adp,
  title={Action-Aware Dynamic Pruning for Efficient Vision-Language-Action Manipulation},
  author={Pei, Xiaohuan and Chen, Yuxing and Xu, Siyu and Wang, Yunke and Shi, Yuheng and Xu, Chang},
  booktitle={Proc. Int. Conf. Learn. Represent. (ICLR)},
  year={2026}
}

@article{vlapruner,
  title={Bridging the Semantic-Action Gap in Visual Token Pruning for Efficient {VLA} Inference},
  author={Liu, Ziyan and Chen, Yeqiu and Cai, Hongyi and Lin, Tao and Yang, Shuo and Liu, Zheng and Zhao, Bo},
  journal={arXiv preprint arXiv:2511.16449},
  year={2025}
}

@article{iaprune,
  title={Training-Free Interaction-Aligned Visual Token Pruning for Efficient Embodied Manipulation},
  author={Cheng, Jintao and Li, Weibin and Wang, Haozhe and Wang, Gang and Zhang, Yipu and Tang, Xiaoyu and Wu, Jin and Chen, Xieyuanli and Liu, Yunhui and Zhang, Wei},
  journal={arXiv preprint arXiv:2603.22991},
  year={2026}
}

@inproceedings{depthwise,
  title={Depth-Wise Probing and Pruning of the Planning Token in a Driving Vision-Language-Action Model},
  author={Babu, Harisankar and Coors, Benjamin and Lang, Christopher and Berkemeyer, Hendrik and Asfour, Tamim and Foell, Simon},
  booktitle={Proc. Eur. Conf. Comput. Vis. (ECCV) Workshops},
  year={2026}
}

@inproceedings{porta,
  title={Prune Once: Retraining-Free Task-Agnostic Pruning for Vision-Language Models},
  author={Kang, Minseok and Kim, Hyunwoo and Kim, Chanyoung and Kim, Minwoo and Lee, Jaekoo and Jung, Dahuin},
  booktitle={Proc. Eur. Conf. Comput. Vis. (ECCV)},
  year={2026}
}

@article{tokenbutler,
  title={{TokenButler}: Token Importance is Predictable},
  author={Akhauri, Yash and AbouElhamayed, Ahmed F. and Dotzel, Jordan and Zhang, Zhiru and Rush, Alexander M. and Huda, Safeen and Abdelfattah, Mohamed S.},
  journal={arXiv preprint arXiv:2503.07518},
  year={2025}
}

@article{dora,
  title={{DORA}: Dynamic Online Reinforcement Agent for Token Pruning in Vision Transformers},
  author={Wu, Yifei and Zhang, Han and Chen, Lin and Yang, Ming},
  journal={arXiv preprint arXiv:2604.08812},
  year={2026}
}

@article{qwen25vl,
  title={{Qwen2.5-VL} Technical Report},
  author={Bai, Shuai and Chen, Keqin and Liu, Xuejing and Wang, Jialin and Ge, Wenbin and Song, Sibo and Dang, Kai and Wang, Peng and Wang, Shijie and Tang, Jun and others},
  journal={arXiv preprint arXiv:2502.13923},
  year={2025}
}

@misc{openp2p,
  title={Scaling Behavior Cloning Improves Causal Reasoning: An Open Model for Real-Time Video Game Playing},
  author={Yue, Yuguang and Salia, Irakli and Hunt, Samuel and Green, Chris and Shi, Wenzhe and Hunt, Jonathan J.},
  year={2026},
  eprint={2601.04575},
  archivePrefix={arXiv},
  primaryClass={cs.AI}
}
